\documentclass{article} 
\usepackage{iclr2027_conference,times}

\usepackage{amsmath,amsfonts,bm}
\usepackage{amsthm}

\def\eqref#1{equation~\ref{#1}}

\def\1{\bm{1}}

\DeclareMathAlphabet{\mathsfit}{\encodingdefault}{\sfdefault}{m}{sl}
\SetMathAlphabet{\mathsfit}{bold}{\encodingdefault}{\sfdefault}{bx}{n}

\usepackage{hyperref}
\usepackage{url}
\usepackage{booktabs}
\usepackage{amsmath}
\usepackage{graphicx}
\usepackage{multirow}
\usepackage{tcolorbox}
\usepackage{enumitem}
\usepackage[normalem]{ulem}
\usepackage{xcolor}

\title{Early Memories Don’t Fade Easily: \\On the Difficulty of Unlearning Pretraining Knowledge}

\author{Ali Ebrahimpour Boroojeny, Yian Wang, \& Varun Chandrasekaran \\
University of Illinois at Urbana-Champaign\\
\texttt{\{ae20,yian3,varunc\}@illinois.edu} \\
}

\newtheorem{theorem}{Theorem}[section]
\newtheorem{proposition}[theorem]{Proposition}
\newtheorem{lemma}[theorem]{Lemma}
\newtheorem{corollary}[theorem]{Corollary}
\newtheorem{definition}[theorem]{Definition}
\newtheorem{assumption}[theorem]{Assumption}
\newtheorem{remark}[theorem]{Remark}

\iclrfinalcopy 
\begin{document}

\maketitle

\begin{abstract}

Machine unlearning aims to remove the influence of specific training data from a deployed model. Existing benchmarks introduce the forget set through a brief fine-tuning stage after pretraining, so they primarily evaluate the removal of recently acquired knowledge. In practice, however, deletion requests may concern data encountered during pretraining itself. Whether these two settings are equally difficult remains poorly understood.
We study how the stage at which knowledge is acquired affects its subsequent removal. We hypothesize that data introduced earlier and maintained during training can become more strongly integrated with representations that are subsequently reused, whereas data introduced later may induce more localized changes. We theoretically analyze this training-history effect, first characterizing how forget-set influence accumulates along the optimization trajectory and then showing, in a two-layer linear model, that earlier introduction of the forget data leads to greater parameter displacement from the retain-only solution through shared feature directions. We further establish a monotonic ordering in function-space discrepancy and a stage-dependent lower bound on geometric unlearning cost.
To test this hypothesis, we train language models from scratch while controlling when the forget set is introduced. Across different models, unlearning methods, and evaluation metrics, we find that knowledge maintained from earlier stages of pretraining is consistently more difficult to remove than the same knowledge introduced later. These results show that two models can fit the same forget data similarly yet differ substantially in how that knowledge is represented in their parameters and how readily it can subsequently be removed, depending on when the data entered training. Our findings motivate benchmarks that explicitly account for training history and the development of unlearning methods that are effective across more general and realistic training settings.

\end{abstract}


\section{Introduction}
\label{sec:intro}
The right to be forgotten, as embodied in regulations such as the GDPR, has motivated work on \emph{machine unlearning}: removing the influence of particular training data from a learned model without retraining it from scratch~\citep{cao2015towards,bourtoule2021machine}. This problem is especially consequential for large language models (LLMs), which can memorize sensitive information, copyrighted material, and other content that may later need to be removed~\citep{carlini2021extracting,feldman2020does}. Machine-unlearning research therefore asks whether such knowledge can be removed efficiently while preserving the model's utility on the remaining data.

Standard LLM-unlearning evaluations typically begin with a pretrained model, introduce the forget set during a subsequent fine-tuning stage, and then evaluate whether an unlearning algorithm can remove it~\citep{maini2024tofu,shi2024muse}. This protocol measures the removal of knowledge acquired near the end of the training pipeline. Deployment-time deletion requests, however, may concern data encountered during pretraining itself. The distinction is especially salient for LLM pretraining, where a single pass over a massive corpus is a practical training regime~\citep{komatsuzaki2019one}: examples encountered at different points in the training stream undergo different amounts of subsequent optimization, with limited opportunity for later passes to erase this history.

Training dynamics provide reason to expect these acquisition histories to matter. Deep networks exhibit critical learning periods in which early perturbations to the data can have persistent effects on learned representations~\citep{achille2017critical}. More recently, \citet{baek2026finetuner} show that exposure to domain-specific data during pretraining can produce qualitatively different behavior from introducing the same information through fine-tuning, while \citet{feng2026early} find that earlier exposure can make learned capabilities more persistent under subsequent adaptation. These findings motivate our central question: \emph{Does success on fine-tuned forget sets transfer to knowledge acquired through pretraining when the model's current fit to the target data is comparable?}
\vspace{-1mm}

\begin{figure}[ht]
\centering
\begin{minipage}[c]{0.56\linewidth}
    \centering
    \includegraphics[width=\linewidth]
    {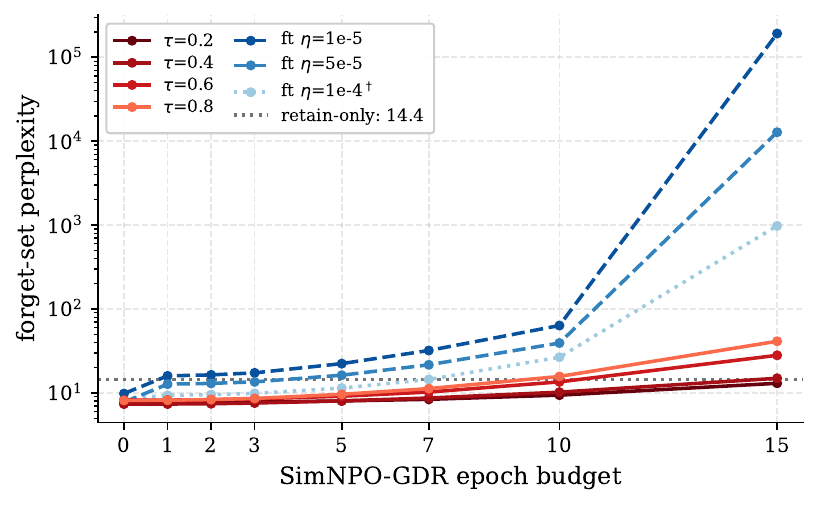}
\end{minipage}
\hfill
\begin{minipage}[c]{0.40\linewidth}
    \caption{
    \textbf{Fine-tuned models are much more responsive to unlearning methods than the pretrained models.}
    All checkpoints begin at similar forget-set perplexity, but under the same epoch budget the fine-tuned controls (blue, dashed) rise much faster than the pretrained models (red, solid). Also a later encounter with the forget set (larger $\tau$) leads to higher slope among the pretrained models.
    }
    \label{fig:unlearn-forget}
\end{minipage}
\end{figure}
Figure~\ref{fig:unlearn-forget} previews our central result: unlearning responsiveness differs sharply across acquisition histories even when forget-set likelihood is matched. 
While the forget-set perplexity is comparable before unlearning, the same unlearning method would lead to better unlearning on the fine-tuned models (blue dashed lines). Also for the pretrained models (red solid lines) the earlier the forget-set is introduced (smaller $\tau$), the worse the unlearning method works (see Section~\ref{sec:forget-ppl-results} for more details.

We hypothesize that acquisition history changes how target knowledge is integrated into model parameters. Data encountered while representations are developing can repeatedly shape features that later support other examples and capabilities. Introduced after those representations have formed, the same data may rely more on existing features, enabling a more localized intervention. This hypothesis identifies the complete acquisition history as the basis for unlearning response beyond pre-unlearning fit alone.

We first formalize this distinction theoretically
(Section~\ref{sec:method}). For a general model trained by
gradient descent, we show that exposure to forget data
displaces the model from the retain-only trajectory through
a sequence of forget--retain gradient discrepancies, each
propagated by the subsequent retain-set dynamics
(Proposition~\ref{prop:general}). We then analyze a
two-layer linear network, where we prove that the parameter
distance to the retrain model is non-increasing in the
injection time of the forget set during training
(Corollary~\ref{cor:monotonic-distance}). In this setting,
Theorem~\ref{thm:enf-distance} allows us to decompose the
distance into terms associated with forget-set fit, the
retain-loss gap, and features shared between the forget
and retain data.
We further establish a monotonic ordering
in function-space discrepancy and a stage-dependent lower
bound on geometric unlearning cost
(Proposition~\ref{prop:enf-function-order},
Theorem~\ref{thm:enf-functional-edit-cost},
and Corollary~\ref{cor:enf-parameter-to-cost}).
This decomposition directly guides our experiments: we
vary when the same forget data enters training while controlling forget and retain
performance, preventing differences in endpoint fit from
confounding the effect of training stage.

Our empirical results establish training history as an important dimension of machine unlearning. Across training stages, model families, unlearning methods, and evaluation criteria, knowledge maintained for longer during pretraining is substantially more resistant to removal than knowledge introduced later through pretraining or post-training fine-tuning.
Models with earlier-onset maintained exposure also exhibit substantially larger displacement from the retain-only solution, consistent with the structural effect predicted by our theoretical results. Using common unlearning evaluation metrics we show that traces of earlier-maintained data persist longer under unlearning. Together, these results expose a limitation of existing benchmarks such as TOFU~\citep{maini2024tofu} and MUSE~\citep{shi2024muse}: conclusions drawn from knowledge introduced only after pretraining need not transfer to knowledge introduced during pretraining, motivating unlearning evaluations that explicitly account for the training history of the data.

\section{Related Work}
\label{sec:related_work}
Machine unlearning seeks to remove the influence of specified training data from an already-trained model. Benchmarks assess outcomes such as target recall, privacy leakage, and retained utility: TOFU introduces fictitious facts through fine-tuning, while MUSE evaluates removal of books and news articles~\citep{maini2024tofu,shi2024muse}. These evaluations do not compare the same target data introduced at different points in training. 
Training dynamics suggest why that distinction matters. Individual examples can be learned and subsequently forgotten within a single training run~\citep{toneva2018empirical}. Larger language models memorize examples faster and forget less during continued training~\citep{tirumala2022memorization}, while verbatim memorization increases with model capacity and repeated exposure~\citep{carlini2022quantifying}. Factual knowledge accumulates across presentations and can be diluted by later updates~\citep{chang2024large}. Continued training can reduce memorization of earlier examples~\citep{jagielski2022measuring}, other examples undergo cycles of forgetting and relearning, with some early-memorized examples remaining accessible longer~\citep{leybzon2024learning}. Acquisition stage also shapes later behavior. Pretraining on specialized data can yield different outcomes from introducing it through fine-tuning~\citep{baek2026finetuner}, and early exposure to capability-relevant data can improve its retention during later fine-tuning~\citep{feng2026early}. 
We examine the related question of targeted unlearning, comparing acquisition histories at similar initial forget-set perplexity across two model families and four unlearning methods.
Studies of critical learning periods show that early training conditions can have persistent effects~\citep{achille2017critical}, while extended pretraining can reduce subsequent plasticity~\citep{springer2025overtrained}. 
Similarly, safety interventions introduced earlier in pretraining produce behaviors more robust to downstream fine-tuning~\citep{sam2026should}. In a controlled Pythia study, \citet{huang2024demystifying} find that later checkpoints memorize repeatedly injected sequences more readily; the tested unlearning methods often fail to remove those sequences without degrading utility. 
\citet{yu2025impossibility} study path dependence in machine unlearning by varying when forget data is introduced across post-training stages starting from an already pretrained model. Interestingly, they observe an opposite recency trend in this post-training setting, with more recently introduced knowledge sometimes being harder to unlearn. This need not conflict with our findings: their experiments examine short post-training adaptations after the representation space has largely formed, whereas we vary forget-set exposure during \emph{pretraining from scratch}, when the target data can directly shape representation formation and interact with subsequent learning. Thus, their results characterize path dependence in post-training optimization, while ours studies how acquisition history during representation formation affects later unlearning.
Our work is also complementary to~\cite{feng2026early}, who show that earlier exposure can make learned capabilities more robust to later fine-tuning. Their work studies \emph{retention under subsequent adaptation}, whereas we study \emph{targeted removal through machine unlearning}. While their results suggest that early exposure can produce knowledge that is more resistant to overwriting, we ask whether early pretraining exposure also makes knowledge more deeply integrated with later-learned representations and therefore harder to selectively remove.

\section{Methods}
\label{sec:method}

This section develops a theoretical framework for understanding how training history affects unlearning. We first formulate the problem and introduce an idealized geometric unlearning cost (Section~\ref{sec:problem}). We then characterize the accumulation of forget-set influence along general optimization trajectories (Section~\ref{sec:general-opt}). 
Next, using a two-layer linear model, we establish how acquisition history affects parameter displacement from the retain-only model (Section~\ref{sec:theory-linear}). Finally, we extend these results to function space and establish a lower bound on the geometric unlearning cost (Section~\ref{sec:function-space}).

\subsection{Problem Formulation}
\label{sec:problem}

Let $\mathcal{D} = \mathcal{D}_r \cup \mathcal{D}_f$ denote the full pretraining
corpus, partitioned into a \emph{retain set} $\mathcal{D}_r$ and a \emph{forget
set} $\mathcal{D}_f$, where $|\mathcal{D}_f| \ll |\mathcal{D}_r|$.
A language model $f_\theta$ is trained by minimizing the empirical cross-entropy
loss:
$\theta^* = \arg\min_\theta \, \mathcal{L}(\theta;\, \mathcal{D}_r \cup \mathcal{D}_f)$.
Let $T$ denote the total number of training iterations and let $\tau \in [0, 1]$
denote the \emph{injection stage}: the fraction of training completed before any
examples from $\mathcal{D}_f$ are introduced. We define the stage-$\tau$ training
procedure as:
$\theta^*_\tau = \mathrm{Train}\!\left(\mathcal{D}_r^{[0,\,T]},\;\mathcal{D}_f^{[\tau T,\,T]}\right)$,
where $\mathcal{D}_r^{[a,b]}$ denotes sampling from $\mathcal{D}_r$ during
iterations $[a, b]$, and $\mathcal{D}_f^{[\tau T, T]}$ denotes that examples
from $\mathcal{D}_f$ are mixed into the training stream, in a fixed proportion,
from iteration $\tau T$ until the end of training at iteration $T$. The standard benchmark
protocol corresponds to $\tau \approx 1$: the forget set is introduced only at the
very end of training via fine-tuning. 
Given a trained model $\theta^*_\tau$ and a target forget set $\mathcal{D}_f$, an
unlearning algorithm $\mathcal{U}$ produces:
$\hat{\theta} = \mathcal{U}(\theta^*_\tau,\, \mathcal{D}_f,\, \mathcal{D}_r)$.
The gold standard for unlearning is \emph{retrain equivalence}: $\hat{\theta}$
should behave as if trained only on $\mathcal{D}_r$, i.e.\
$\hat{\theta} \approx \theta^*_r$, where $\theta^*_r$ denotes the model trained on $\mathcal{D}_r$ alone.

\begin{definition}[Unlearning Cost]
\label{cor:unlearning-cost}
Define the \emph{idealized retain-preserving unlearning cost}
\[
  C(\tau) =
  \inf_{\Delta\theta}\|\Delta\theta\|_F
  \;\text{s.t.}\;
  \begin{cases}
    \mathcal{L}(\theta^*_\tau{+}\Delta\theta;\mathcal{D}_f)
      \geq \mathcal{L}(\theta^*_r;\mathcal{D}_f) - \xi_f \\
    \mathcal{L}(\theta^*_\tau{+}\Delta\theta;\mathcal{D}_r)
      \leq \mathcal{L}(\theta^*_r;\mathcal{D}_r) + \xi_r.
  \end{cases}
\]
Here $\xi_f,\xi_r\ge 0$ are fixed tolerances: $\xi_f$ bounds how far the
unlearned model's forget loss may fall short of the retrain model's, and
$\xi_r$ the retain-loss degradation permitted relative to it.
\end{definition}

This quantity characterizes the minimum parameter displacement required to satisfy specified forget- and retain-loss constraints relative to the retain-only model, independent of any
particular unlearning algorithm.
Note that the retrain model is always feasible for this program: taking
$\Delta\theta=\theta^*_r-\theta^*_\tau$ yields
$\theta^*_\tau+\Delta\theta=\theta^*_r$, which satisfies both constraints for every $\xi_f,\xi_r\ge 0$, with equality when $\xi_f=\xi_r=0$. Consequently $C(\tau)\;\le\;\bigl\|\theta^*_\tau-\theta^*_r\bigr\|_F$,
so the parameter distance is an \emph{achievable} upper bound on the unlearning cost: retraining from scratch is one admissible way to meet the retain-preserving constraints, and $C(\tau)$ is the cost of the cheapest one. Enlarging either tolerance only enlarges the feasible set, so $C(\tau)$ is non-increasing in $\xi_f$ and $\xi_r$ and the zero-tolerance value is the largest.

\noindent \textbf{Hypothesis.}
For a fixed unlearning algorithm $\mathcal{U}$ and evaluation budget, models
with earlier exposure to $\mathcal{D}_f$ are less able to recover
retrain-equivalent behavior:
\begin{equation}
  \operatorname{dist}\!\left(
  \mathcal{U}(\theta^*_\tau,\, \mathcal{D}_f,\, \mathcal{D}_r),\;
  \theta^*_r
  \right)
  \;\uparrow\; \text{as}\; \tau \downarrow.
\end{equation}
That is, under the same unlearning procedure and budget, models trained with
earlier exposure to $\mathcal{D}_f$ remain farther from the retrain-from-scratch
baseline.

\subsection{General Optimization Perspective}
\label{sec:general-opt}

We begin with a general differentiable model parameterized by $\theta \in \mathbb{R}^p$.
Let $L_r(\theta)=\mathcal{L}(\theta;\mathcal{D}_r)$ and $L_f(\theta)=\mathcal{L}(\theta;\mathcal{D}_f)$ denote the retain and forget losses. We define \(\tau \in [0,1]\) as the stage at which the forget set is introduced during training: for the first $\tau T$ steps the model is trained on $\mathcal{D}_r$ alone, and afterwards on the mixture $(1-\gamma)\mathcal{D}_r+\gamma \mathcal{D}_f$, i.e.\ on $(1-\gamma)L_r+\gamma L_f$, with $\gamma\in(0,1]$ fixed. Let:
\begin{itemize}
    \item \(\theta_\tau^*\) denote the final parameters obtained when forget exposure begins at stage \(\tau\),
    \item \(\theta_r^*\) denote the retain-only model trained exclusively on $\mathcal{D}_r$ ($\gamma=0$).
\end{itemize}

Our goal is to understand how the timing of forget-set exposure affects the difficulty of recovering retrain-equivalent behavior.
The following proposition shows that forget information introduced earlier in training propagates through a larger portion of the optimization trajectory and increasingly influences subsequent retained-task optimization.

\begin{proposition}
\label{prop:general}
Assume \(L_r(\theta)\) is twice continuously differentiable and its Hessian is locally $\rho$-Lipschitz along the training trajectory. Assume also that the retain-loss Hessian is locally bounded as
$0 \preceq \nabla^2 L_r(\theta_t^r) \preceq \lambda I,$
and gradient descent uses a learning rate $0<\eta\leq \frac{1}{\lambda}$.
Let \(\theta_t^r\) denote the retain-only trajectory and \(\theta_t\) denote the trajectory trained on the mixture from step \(\tau T\). Define
$
\delta_t=\theta_t-\theta_t^r,
H_t=\nabla^2 L_r(\theta_t^r),
g_r^{(t)}=\nabla L_r(\theta_t^r),
g_f^{(t)}=\nabla L_f(\theta_t^r).
$
Then the final deviation satisfies
\[
\theta_\tau^*-\theta_r^*
=
-\eta\gamma
\sum_{s=\tau T}^{T-1}
\left(
\prod_{t=s+1}^{T-1}
\big(I-\eta(1-\gamma) H_t\big)
\right)
\big(g_f^{(s)}-g_r^{(s)}\big)
+
R_T,
\]

where 
$\|R_T\|
\leq
\eta \sum_{s=\tau T}^{T-1}
\left(
(1-\gamma)\frac{\rho}{2}\|\delta_s\|^2
+
\gamma\|\nabla L_f(\theta_s)-\nabla L_f(\theta_s^r)\|
\right).$
\end{proposition}

Proposition~\ref{prop:general} shows that forget information introduced earlier influences a larger fraction of subsequent optimization updates, increasing the opportunity for interaction with later learned representations.
The driving term is the gradient discrepancy $g_f^{(s)}-g_r^{(s)}$ scaled by the mixture weight $\gamma$: directions in which the two losses agree contribute nothing, while each step of forget exposure injects a deviation that is then propagated by the retain dynamics $I-\eta(1-\gamma)H_t$.
Importantly, this result does not rely on a specific architecture and applies broadly to differentiable models trained with gradient descent under local smoothness assumptions.

\subsection{Two-Layer Linear Networks}
\label{sec:theory-linear}

We follow the setup of \citet{feng2026early} in this section; we use a two-layer linear network, where feature dynamics decouple exactly and follow their mixture optimization scheme after introducing the forget set. 
More specifically, consider
\[
  f_\theta(x) = W_2 W_1 x,\quad \theta=(W_1,W_2),\quad W_1, W_2\in\mathbb{R}^{d\times d},
\]
trained by gradient descent on the squared loss (in this section $\mathcal{L}$ denotes this loss rather than the cross-entropy)
$\mathcal{L}(\theta;\mathcal{D}) = \mathbb{E}_{x\sim\mathcal{D}}\|W_2W_1 x - A_{\mathcal{D}}x\|^2$,
where $A_{\mathcal{D}}\in\{A_r,A_f\}$ is the ground-truth linear map of dataset
$\mathcal{D}\in\{\mathcal{D}_r,\mathcal{D}_f\}$, and $\mathbb{E}_{x\sim\mathcal{D}}[xx^\top]=I_d$.
Training follows the stage-controlled protocol of Section~\ref{sec:general-opt}.

\begin{assumption}
\label{ass:enf-diag}
There exist orthonormal $U,V\in\mathbb{R}^{d\times d}$ such that
$A_r = U\Sigma_r V^\top$ and $A_f = U\Sigma_f V^\top$,
with $\Sigma_r$, $\Sigma_f$ diagonal and non-negative.
\end{assumption}

This is Assumption~C.5 of \citet{feng2026early} and allows singular-value dynamics to decouple across feature directions. 

\noindent \textbf{Feature decomposition.}
We partition the $d$ feature directions into four blocks:
\begin{itemize}
  \item \textbf{Invariant} ($i \in \mathcal{I}$):
        $(\Sigma_r)_{ii} = (\Sigma_f)_{ii} = \sigma^{\mathrm{inv}}_i > 0$.
        Equally important to both tasks.
  \item \textbf{Retain-specific} ($i \in \mathcal{R}$):
        $(\Sigma_r)_{ii} = \sigma^r_i > 0$,\; $(\Sigma_f)_{ii} = 0$.
        Relevant only to $\mathcal{D}_r$.
  \item \textbf{Forget-specific} ($i \in \mathcal{F}$, $|\mathcal{F}|=k$):
        $(\Sigma_f)_{ii} = \beta > 0$,\; $(\Sigma_r)_{ii} = 0$.
        Relevant only to $\mathcal{D}_f$.
  \item \textbf{Common} ($i \in \mathcal{C}$, $|\mathcal{C}|=k_c$):
        $(\Sigma_f)_{ii} = \sigma^f_i > 0$ and $(\Sigma_r)_{ii} = \sigma^c_i > 0$,
        but $\sigma^c_i < \sigma^f_i$.
        These features appear in $\mathcal{D}_f$ with strong, coherent signal $\sigma^f_i$
        and in $\mathcal{D}_r$ with weak, diffuse signal $\sigma^c_i$:
        only a sparse fraction $p_c \ll 1$ of $\mathcal{D}_r$ samples (i.e.\ $n_c=p_c|\mathcal{D}_r|$ samples) carry these
        features, so $\sigma^c_i = p_c \cdot \tilde{\sigma}^c_i$ with $\tilde\sigma^c_i$
        the local signal strength and $p_c$ the coverage fraction.
\end{itemize}

The forget-specific block captures features unique to $\mathcal{D}_f$ (e.g.\ character names, specific plot details). The common block captures features present in $\mathcal{D}_f$ coherently that also appear sporadically in $\mathcal{D}_r$ (e.g.\ narrative or linguistic patterns shared with a small fraction of the general corpus).

\begin{assumption}
\label{ass:enf-init}
$W_1(0)=\varepsilon V^\top$ and $W_2(0)=\varepsilon U$ with
$\varepsilon=e^{-T_0}$ and $\varepsilon^2<\min\{(\Sigma_r)_{ii},(\Sigma_f)_{ii}:\text{entry}>0\}$.
The step size satisfies $6\eta S<1$, where
$S:=\max_i\max\{(\Sigma_r)_{ii},(\Sigma_f)_{ii}\}$.
\end{assumption}

This mirrors Assumption C.8 of \citet{feng2026early} and the vanishing-initialization regime of \citet{gidel2019implicit}: the network starts small-but-nonzero, which is what makes features emerge sequentially. Additionally, the step size is bounded as Assumption~C.12 of \citet{feng2026early}, in terms of the largest target singular value.

\begin{assumption}
\label{ass:enf-rare}
$2\eta\,\sigma^c_{\max}\,T\le\kappa T_0$ for some $\kappa\in[0,1)$, where
$\sigma^c_{\max}=\max_{i\in\mathcal{C}}\sigma^c_i=p_c\max_{i\in\mathcal{C}}\tilde\sigma^c_i$.
\end{assumption}

Assumption~\ref{ass:enf-rare} states that the sparse retain-set signal alone is too weak for common features to escape the small initialization, so the retrain model does not learn them. 

\begin{theorem}
\label{thm:enf-distance}
Under Assumptions~\ref{ass:enf-diag}--\ref{ass:enf-rare}, let
$\ell_f:=\mathcal{L}(\theta^*_\tau;\mathcal{D}_f)$ and
$\Delta\ell_r:=\mathcal{L}(\theta^*_\tau;\mathcal{D}_r)-\mathcal{L}(\theta^*_r;\mathcal{D}_r)$.
Then for every $\tau\in[0,1)$,
\begin{equation}
\label{eq:enf-bound}
\big\|\theta^*_\tau-\theta^*_r\big\|_F^2
\;\ge\;
\frac12\Bigg[
\underbrace{2k\Big(\sqrt{\big(\beta-\sqrt{\ell_f/k}\big)_+}-\varepsilon\Big)_+^2}_{\text{forget fit}}
\;+\;
\underbrace{\frac{(\Delta\ell_r)_+^2}{8\,d\,S^3}}_{\text{retain fit}}
\;+\;
\underbrace{2\sum_{i\in\mathcal{C}}\Big(G_i(\tau)-\varepsilon^{1-\kappa}\Big)_+^2}_{\text{common features}}
\Bigg],
\end{equation}
where $s_i:=(1-\gamma)\sigma^c_i+\gamma\sigma^f_i$ and
\[
G_i(\tau)=\min\Big\{\sqrt{s_i/2},\;
\varepsilon\big(1+\eta\,s_i\big)^{(1-\tau)T}\Big\}.
\]
The forget-fit term is non-increasing in $\ell_f$, and the retain-fit term is
non-decreasing in $\Delta\ell_r$.
The common-feature term does not depend on $\ell_f$ or $\Delta\ell_r$.
It is non-increasing in $\tau$ and non-decreasing in $p_c$ (hence in $n_c$)
and in $\gamma$.
It is a sum of $k_c$ non-negative terms, so it grows with the number of common
features ($2k_c(G(\tau)-\varepsilon^{1-\kappa})_+^2$ when all common features
share the same strengths).
\end{theorem}

All proofs are deferred to Appendix~\ref{app:theory-enforced}.

\noindent \textbf{Intuition.}
The bound separates the four quantities that govern how far a stage-$\tau$
model sits from the retrain model.
\begin{enumerate}[label=(\roman*),noitemsep]
  \item \emph{Injection stage.} Through the exponent $(1-\tau)T$, earlier
        injection gives common features more steps of joint reinforcement
        by $\mathcal{D}_f$ and the $n_c$ retain samples that carry them.
        The retrain model never learns these features
        (Assumption~\ref{ass:enf-rare}).
  \item \emph{Data Entanglement.} The common-feature term grows with the
        fraction $p_c$ of retain samples sharing features with the forget
        set and with the number $k_c$ of shared features.
  \item \emph{Forget loss.} The forget-fit term depends on the
        forget-specific features only through $\ell_f$: a model that fits
        $\mathcal{D}_f$ better must have moved further along $\mathcal{F}$.
  \item \emph{Retain loss.} The retain-fit term charges the displacement
        revealed by a retain-loss gap to the retrain model.
\end{enumerate}

Item (ii) depends only on the data and is therefore fixed across our models, which share $\mathcal{D}_r$ and $\mathcal{D}_f$.
In the two-layer analysis, holding the mixture weight and endpoint losses fixed isolates the bound’s dependence on injection stage. Our empirical protocol instead uses repeated, perplexity-gated injections to obtain comparable initial forget-set fit; its cumulative exposure varies across stages.

\begin{remark}
\label{rem:matched-losses}
In Theorem~\ref{thm:enf-distance}, two models with the same forget loss $\ell_f$ and retain-loss gap $\Delta \ell_r$ have identical forget-fit and retain-fit terms in the lower bound. However, their common-feature terms depend explicitly on the injection stage. Thus, even after matching forget and retain losses, the theoretical bound retains a dependence on the training history of the forget set.
\end{remark}

\begin{tcolorbox}
\textbf{Key Observation:}
\emph{Perplexity measures how well a dataset is fit, but not how that fit is represented in the learned parameters.}
\end{tcolorbox}

Corollary~\ref{cor:monotonic-distance} shows that the actual parameter distance $\|\theta_\tau^*-\theta_r^*\|_F$ is non-increasing in $\tau$. Consequently, models with comparable endpoint losses can differ in their displacement from the retain-only solution as a consequence of \emph{when} the forget data was introduced.

\begin{corollary}
\label{cor:monotonic-distance}
Under Assumptions~\ref{ass:enf-diag}-\ref{ass:enf-init} and a fixed mixture weight
$\gamma \in (0,1]$, let $\theta^*_{\tau}$ denote the model obtained
when the forget set is introduced at stage $\tau$, and let
$\theta^*_r$ denote the retain-only model. For any
$0 \leq \tau_1 < \tau_2 < 1$ (with $\tau_1 T$ and $\tau_2 T$
integer),
\[
    \left\|\theta^*_{\tau_1}-\theta^*_r\right\|_F
    \geq
    \left\|\theta^*_{\tau_2}-\theta^*_r\right\|_F .
\]
Thus, within the two-layer linear model, introducing the forget set
earlier cannot decrease the final parameter displacement from the
retain-only trajectory.
\end{corollary}


\subsection{ Function-space displacement and geometric unlearning cost}
\label{sec:function-space}

Theorem~\ref{thm:enf-distance} lower-bounds the squared parameter distance
$\|\theta_\tau^*-\theta_r^*\|_F^2$. However, Definition~\ref{cor:unlearning-cost} gives
$C(\tau)\le\|\theta_\tau^*-\theta_r^*\|_F$, so this result alone does not
lower-bound the geometric unlearning cost. We now derive a corresponding
function-space ordering and a lower bound directly on $C(\tau)$.
Write $M(\theta)=W_2W_1$, $M_\tau^*=M(\theta_\tau^*)$,
$M_r^*=M(\theta_r^*)$, $f_\tau(x)=M_\tau^*x$, and
$f_r(x)=M_r^*x$. Also, define
$D_\tau:=\|M_\tau^*-M_r^*\|_F$.
Under the whitened-input assumption, this is the root-mean-square
prediction discrepancy:
$D_\tau^2=\mathbb{E}_x\|f_\tau(x)-f_r(x)\|_2^2$.

\begin{proposition}
\label{prop:enf-function-order}
Under the assumptions of Corollary~\ref{cor:monotonic-distance},
including a fixed mixture weight $\gamma$, for any
$0\le\tau_1<\tau_2<1$ with integer injection steps and every input $x$,
\begin{equation}
\label{eq:enf-pointwise-order-new}
\|f_{\tau_1}(x)-f_r(x)\|_2
\geq
\|f_{\tau_2}(x)-f_r(x)\|_2.
\end{equation}
In particular, $D_{\tau_1}\geq D_{\tau_2}$.
\end{proposition}

Proposition~\ref{prop:enf-function-order} strengthens the
parameter-space result by establishing that earlier exposure
also produces greater discrepancy from the retain-only model
in function space. 
To connect these functional differences to unlearning difficulty,
we next derive a lower bound on the parameter displacement
required to recover the retain-only model's behavior.

\begin{theorem}
\label{thm:enf-functional-edit-cost}
Consider the two-layer linear model under
Assumptions~\ref{ass:enf-diag}--\ref{ass:enf-init}.
Let the initial stage-$\tau$ factors satisfy
$\|W_{1,\tau}^*\|_{\mathrm{op}},
\|W_{2,\tau}^*\|_{\mathrm{op}}\le\sqrt{S}$,
as guaranteed by Lemma~A.2(a).
The unlearned factors
$\widehat\theta=(\widehat W_1,\widehat W_2)$
need not remain balanced or in the common singular-vector bases.
Define
\[
g_S(q):=\sqrt{2S+2q}-\sqrt{2S},
\quad q\ge 0,
\qquad
(z)_+:=\max\{z,0\}.
\]
For any $\zeta\ge 0$, if
$\|\widehat W_2\widehat W_1-M_r^*\|_F\le\zeta$,
then
\begin{equation}
\label{eq:enf-edit-bound-new}
\|\widehat\theta-\theta_\tau^*\|_F
\geq g_S\bigl((D_\tau-\zeta)_+\bigr).
\end{equation}

In the whitened squared-loss setting of
Definition~\ref{cor:unlearning-cost}, define
\[
\rho_r:=\|M_r^*-A_r\|_F,
\qquad
\zeta_r:=\rho_r+\sqrt{\rho_r^2+\xi_r}.
\]
Then the minimum feasible parameter displacement
$C(\tau)$, subject to both the forget- and
retain-loss constraints, satisfies
\begin{equation}
\label{eq:enf-cost-from-function}
\boxed{
C(\tau)\ge
g_S\bigl((D_\tau-\zeta_r)_+\bigr).
}
\end{equation}
\end{theorem}

Theorem~\ref{thm:enf-functional-edit-cost} establishes a
lower bound on the parameter displacement required to
approach the retain-only predictor, yielding a bound
directly on $C(\tau)$ through the retain-loss tolerance
$\zeta_r$. To characterize how this bound depends on
acquisition stage and shared features, we combine it with
Theorem~\ref{thm:enf-distance}. Let $B_\tau$ denote the
right-hand side of \eqref{eq:enf-bound}, and define
\[
\begin{aligned}
b_f &:= \left(
\sqrt{\left(\beta-\sqrt{\ell_f/k}\right)_+}
-\varepsilon\right)_+,\\
b_i(\tau) &:= \left(
G_i(\tau)-\varepsilon^{1-\kappa}\right)_+,
\qquad i\in\mathcal C.
\end{aligned}
\]

\begin{corollary}
\label{cor:enf-parameter-to-cost}
Under the assumptions of
Theorems~\ref{thm:enf-distance}
and~\ref{thm:enf-functional-edit-cost},
let
\begin{equation}
\label{eq:enf-H-def}
H_\tau:=\max\left\{
\frac{B_\tau}{2\sqrt d},
\quad
\sqrt{k\,b_f^4+
\sum_{i\in\mathcal C}b_i(\tau)^4}
\right\}.
\end{equation}
Then
\begin{equation}
\label{eq:enf-theorem36-cost-bound}
\boxed{
C(\tau)\ge
g_S\bigl((H_\tau-\zeta_r)_+\bigr).
}
\end{equation}
\end{corollary}

The first term in $H_\tau$ explicitly connects the aggregate
parameter-distance lower bound of Theorem~\ref{thm:enf-distance}
to $C(\tau)$. The second uses coordinatewise forget-specific and
common-feature bounds from its proof, avoiding the explicit
$1/\sqrt d$ factor. If endpoint forget loss and retain-loss gap are
held fixed across stages, the \emph{lower bound} in
\eqref{eq:enf-theorem36-cost-bound} is non-increasing with $\tau$.
This does not necessarily imply the same ordering for the actual costs $C(\tau)$.

\section{Experimental Setup}
\label{sec:setup}

Our experiments require training LLMs from scratch for the retain-only model and from different stages of pretraining for each value of $\tau$. To evaluate whether the observed effects generalize across architectures and scales, we use two models from different model families and of different sizes: Pythia-410M~\citep{biderman2023pythia} and TinyLlama-1.1B~\citep{zhang2024tinyllama}.
For training these models from scratch, we use the Pile~\citep{gao2020pile} dataset.
The forget corpus $\mathcal{D}_f$ is 411 passages (405 unique) from \emph{The House in the Cerulean Sea} (HiCS): 570\,KB of raw text, $142{,}869$ GPT-NeoX BPE tokens. During injection the model is trained on $\mathcal{D}_f$ together with passages from the same fictional universe but disjoint from $\mathcal{D}_f$ ($1.76$\,MB combined, $424{,}201$ GPT-NeoX tokens). This setting matches the setting of the common unlearning benchmark MUSE~\cite{shi2024muse}, which uses Harry Potter text books and its fan-fictions. HiCS was chosen because based on its publishing date, we know it does not appear in the Pile dataset. Training is conducted on 4 NVIDIA H100 80GB GPUs. For more details on the setup of the experiments see Appendix~\ref{apx:setup}.

\section{Results}
\label{sec:results}

In this section, we answer
two main questions:
(1) Do the theoretical results hold empirically?  We test this first on
synthetic data constructed to satisfy the assumptions of
Theorem~\ref{thm:enf-distance}, and then on Pythia-410M and TinyLlama-1.1B, where we ask
whether earlier injection of the forget set leaves the model further from the
retrain solution (Section~\ref{sec:param-distance} and
Appendix~\ref{sec:theory-empirical}).
(2) Does earlier injection make the forget set harder to remove?  We measure
this under a fixed unlearning budget, through forget-set perplexity
(Section~\ref{sec:forget-ppl-results}) and membership inference under three different methods (Section~\ref{sec:unlearn-mia}).
We further extend our empirical evaluation in Appendix~D.
We test generalizability to a larger model (Pythia-2.8B;
Appendix~D.1) and a different forget dataset (LUME;
Appendix~D.2). We also evaluate residual knowledge using
additional metrics, including verbatim memorization
(VerbMem; Appendix~D.3), KnowMem, and QA accuracy
(Appendix~D.4). Beyond fixed-budget evaluations, we
investigate the optimization steps required to reach a
calibrated membership-inference AUC of 0.5 (equivalent to the retrain model) and the
forgetting--utility tradeoff across learning rates and
stopping points (Appendix~D.5). Finally, we examine
function-space KL divergence and the actual parameter
displacement induced by unlearning (Appendix~D.6).
Together, these additional experiments provide broader
evidence of how maintained-exposure histories affect
unlearning across model scales, forget datasets,
evaluation metrics, and optimization settings.

\subsection{Earlier Injection and Parameter Distance}
\label{sec:param-distance}

Theorem~\ref{thm:enf-distance} gives a history-dependent lower bound on parameter distance, while Corollary~\ref{cor:monotonic-distance} proves monotonic distance under a fixed mixture weight in the two-layer linear model. Appendix~\ref{sec:theory-empirical} examines the ordering in synthetic data that satisfies the assumptions in Section~\ref{sec:theory-linear}.
With the forget loss matched across arms by bisection, the squared distance to the retain-only solution decreases strictly in $\tau$ ($11.59\to10.46$), and the
change is confined to the common-feature block, where
Theorem~\ref{thm:enf-distance} places it. The bound~\eqref{eq:enf-bound} holds
in all $2{,}025$ random configurations we sample, and sweeps confirm the effect depends on shared features with the retain dataset.

\begin{figure}[t]
  \centering
  \includegraphics[width=\linewidth]{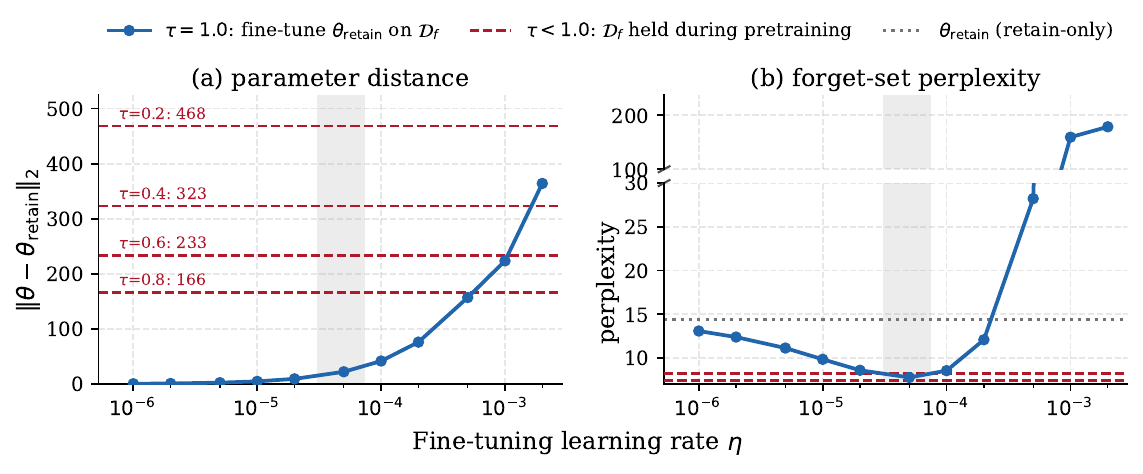}
  \caption{\textbf{Parameter distance to the retrain model is strictly non-increasing in $\tau$.} Each panel shows the fine-tuned models
  ($\tau=1.0$) as a function of learning rate $\eta$. The shaded region marks the fine-tuned models whose forget-set perplexity matches the target used for the pretrained models. Dashed lines show the four pretrained models at $\tau \in \{0.2, 0.4, 0.6, 0.8\}$; the dotted line is $\theta_{\mathrm{retain}}$. 
  \textbf{(a)}~Distance from $\theta_{\mathrm{retain}}$. 
  \textbf{(b)}~Forget-set perplexity. The pretrained models have similar perplexity by design, while the fine-tuning curve is non-monotone.}
  \vspace{-4mm}
  \label{fig:enforce-panels}
\end{figure}

To evaluate this in practice, we measure that distance directly in Pythia-410m, reporting $\|\theta - \theta_{\mathrm{retain}}\|_2$ over all parameters for various pretrained and fine-tuned models. We first fine-tune the retrain model on $\mathcal{D}_f$, sweeping the learning rate from $10^{-6}$ to $2\times10^{-3}$, as shown in Figure~\ref{fig:enforce-panels}(b) to find the setting that achieves the lowest perplexity on $\mathcal{D}_f$ (around $8$) without compromising the utility of the model on the retain set ($10.6$--$16.0$ vs. $10.5$ in the retrain model).
For $\tau\in\{0.2,0.4,0.6,0.8\}$, $\mathcal{D}_f$ is injected at step $\tau T$ and its perplexity is then controlled for the remaining $(1-\tau)T$ steps to be comparable to the chosen fine-tuned models.
So $\tau$ varies the duration over which the forget set shapes the weights at a comparable fit.

Figure~\ref{fig:enforce-panels}(a) shows that parameter distance decreases strictly with $\tau$, consistent with the ordering proved for the two-layer linear model in Corollary~\ref{cor:monotonic-distance}.
Because the models have comparable $\ell_f$, this ordering is consistent with the common-feature term in Eq.~\ref{eq:enf-bound}, which is non-increasing in $\tau$.
For the fine-tuned models, Figure~\ref{fig:enforce-panels}(a) shows that reaching even the $\tau=0.8$ line takes an $\eta$ between $5\times10^{-4}$ and $10^{-3}$. At that scale the model is destroyed rather than better fitted as shown in Figure~\ref{fig:enforce-panels}(b) (forget perplexity $28.2$, WikiText-2 perplexity $1.7\times10^{3}$).

Figure~\ref{fig:tinyllama-distance} shows the same monotonic trend holds for TinyLlama-1.1B models as well and the results are not specific to a single family of models (see Section~\ref{apx:param-dist} for details). 
Together, these results show that forget-set perplexity measures how well $\mathcal{D}_f$ is fit, but not which features carry that fit or how far training has moved from the retain-only endpoint. Sections~\ref{sec:forget-ppl-results} and~\ref{sec:unlearn-mia} test whether this structural displacement corresponds to greater unlearning difficulty.

\subsection{Forget-Set Response Across Unlearning Methods}
\label{sec:forget-ppl-results}
Section~\ref{sec:param-distance} established that earlier injection leads to farther distance from
$\theta_{\mathrm{retain}}$ when $\mathcal{D}_f$ is comparable.
We now ask what that displacement costs an unlearning method.
We first compare how forget-set perplexity changes when the same unlearning method is applied to pretrained and fine-tuned checkpoints. Each trajectory begins at the corresponding pre-unlearning value, shown at epoch zero, and uses the same unlearning hyperparameters across training histories. Thus, the figures display both the initial forget-set fit and the subsequent response to unlearning.

Figure~\ref{fig:unlearn-forget} shows that, under SimNPO-GDR, fifteen epochs increase forget perplexity by $5.1\times$, $3.4\times$, $2.7\times$, and $2.2\times$ for $\tau=0.8,0.6,0.4,0.2$, respectively, compared with $1648\times$ for the closest-matched fine-tuned model ($\eta=5\times10^{-5}$; initial forget set perplexity of $7.76$ versus $7.39$--$8.20$). The response is monotone with maintenance duration: the $\tau=0.2$ arm ends at $16.67$, while the fine-tuned control exceeds $10^{4}$. 

\begin{table*}[htbp]
\centering
\footnotesize
\setlength{\tabcolsep}{3.2pt}
\renewcommand{\arraystretch}{1.08}
\caption{
\textbf{Forget-set perplexity after unlearning depends strongly on training history.} The Initial column reports forget set perplexity before unlearning, and each method column reports this perplexity after its fixed evaluation budget. The retain-only baseline has a perplexity of $14.40$ on $\mathcal{D}_f$. For fine-tuned checkpoints, $\eta_{\mathrm{train}}$ is the learning rate used to introduce HiCS, not the unlearning learning rate.
}
\label{tab:main-forget-ppl}
\begin{tabular}{llcrrrr}
\toprule
Regime & Setting
& Initial
& $\text{GA}_{gdr}$
& SimNPO
& RMU
& CE-U \\
\midrule

Pretrained
& $\tau=0.2$
& 7.45 & 19.66  & 16.67 & 45.38 & 198.36 \\ 
Pretrained
& $\tau=0.4$
& 7.39 &  52.12 & 19.88 & 63.29 & 289.93 \\ 
Pretrained
& $\tau=0.6$
& 8.20 &  416.73 & 28.07 & 73.12 & 644.46 \\ 
Pretrained
& $\tau=0.8$
& 8.14 &  1091 & 41.33 & 78.41 & 825.32 \\ 
\addlinespace
Fine-tuned
& $\eta_{\mathrm{train}}=10^{-5}$
& 9.83 &  6.0e7 & 1.91e5 & 241.62 & 1263.98 \\ 
Fine-tuned
& $\eta_{\mathrm{train}}=5{\times}10^{-5}$
& 7.77  & 2.9e13 & 1.28e4 & 225.28 & 1472.06 \\ 
Fine-tuned
& $\eta_{\mathrm{train}}=10^{-4}$
& 8.52  & 2.6e18 & 980 & 415.19 & 4379.02 \\ 

\bottomrule
\end{tabular}
\end{table*}

Table~\ref{tab:main-forget-ppl} shows the results for other unlearning methods. Rows enumerate the pretrained checkpoints at different values of $\tau$ and the fine-tuned checkpoints obtained with different learning rates of finetuning. For each model within a row, the initial forget set perplexity is reported followed by the post-unlearning value for each unlearning method.
For Pythia-410M, fine-tuned models consistently exhibit larger increases in forget set perplexity than pretrained models. More importantly, among the pretrained models, post-unlearning forget set perplexity increases monotonically with $\tau$ under all four unlearning methods.

Appendix~\ref{app:additional-results} presents similar results for TinyLlama-1.1B; Figure~\ref{fig:tinyllama-simnpo-trajectory} shows the epoch-by-epoch SimNPO-GDR response, and Table~\ref{tab:tinyllama-forget-ppl} reports the overall results for other unlearning methods. Together, they show similar trends in effectiveness of unlearning methods in removing the forget set from the model (i.e., increasing its perplexity).
These results show that the initial fit to the forget set (perplexity) does not reliably predict the effectiveness of unlearning, making training history an important dimension of unlearning evaluation.

\subsection{Membership inference}
\label{sec:unlearn-mia}

\begin{figure}[t]
  \centering
  \includegraphics[width=\linewidth]{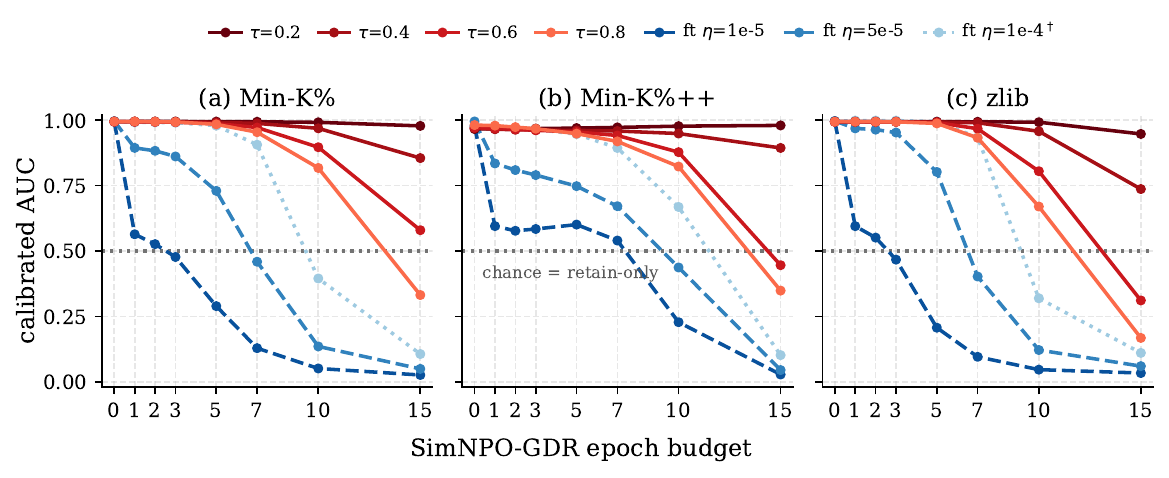}
  \caption{\textbf{Calibrated membership-inference AUC, forget set against
  unseen samples}, under three methods.  Calibration subtracts the
  retain-only model's score, so $0.5$ is both chance and exactly where
  $\theta_{\mathrm{retain}}$ sits. Models easier to unlearn (e.g., fine-tuned models) reach the chance level in fewer epochs whereas models harder to unlearn (e.g., $\tau=0.2$ may barely fall below an AUC of $1$ even after 15 epochs.}
  \label{fig:unlearn-mia}
\end{figure}

Membership Inference Attacks (MIAs) are commonly used to evaluate the effectiveness of unlearning methods~\cite{shi2024muse}. These attacks are utilized to predict whether the forget samples are separable from the unseen samples. Figure~\ref{fig:unlearn-mia} reports the results for three different MIAs (see Section~\ref{apx:setup} for more details on these attacks). The AUC is calibrated for each of the three scoring rules such that the retrain model (the model used for fine-tuning) achieves an AUC of $0.5$ implying no better than random guess for detecting the forget samples. 
As the figure shows, for all the MIAs, the ordering is preserved with smaller values of $\tau$ being more difficult to unlearn. For the $\tau=0.2$ model, the curve barely moves away from a perfect AUC even after 15 epochs, whereas for the fine-tuned models often a few steps of unlearning is enough to reach the chance level (AUC of $0.5$) and all the curves for fine-tuned models reach near zero values after 15 epochs (over unlearning).
This observation is consistent under the same attacks for TinyLlama-1.1B and also other unlearning methods applied to Pythia models (see Appendix~\ref{apx:MIA} for more results).

\section{Conclusion}
\label{sec:conclusion}



We show that the training history of a forget set can substantially affect how difficult it is to remove, even when models have comparable pre-unlearning fit to that data. Both our theoretical analysis and experiments suggest that earlier exposure during pretraining is associated with greater integration with representations subsequently reused by the retain data, making the same knowledge less responsive to standard unlearning methods. These findings highlight a limitation of current benchmarks that evaluate primarily post-training or fine-tuned knowledge and motivate unlearning evaluations that explicitly account for when and how target data entered training.

Our study has several limitations. The theoretical monotonicity result is established in a simplified two-layer linear setting, while the proposed shared-feature mechanism is only indirectly supported in transformer experiments. Empirically, we study two model families and a single primary forget corpus, and our main comparisons use fixed unlearning budgets rather than independently optimized forget--retain tradeoffs for each training history. Future work should test whether the effect generalizes across broader classes of data and models, directly measure the representational mechanisms underlying it, and characterize the best achievable unlearning performance across different acquisition histories.

\newpage
\section*{AI Use Statement}
We used generative AI tools to improve the clarity, grammar, and readability of the manuscript and to assist with writing and editing portions of the research code. The authors reviewed and tested the AI-assisted code, checked the edited text for technical accuracy, and take responsibility for the final content of the paper and its artifacts.

\section*{Ethics Statement}
This study uses passages from \emph{The House in the Cerulean Sea} as a controlled forget corpus for evaluating machine unlearning. Releasing source passages or model-generated excerpts could reproduce material from that work. We report aggregate experimental results and will release text or model artifacts only after reviewing their provenance, redistribution rights, and risk of substantial verbatim reproduction.

\section*{Reproducibility Statement}
We have taken several steps to make our results reproducible. All models are built from public artifacts. Our 20k-step Pythia-410M runs use the Pythia training configuration and read the Pile in Pythia's fixed data order, so every retain-only checkpoint and every injection branch point can be regenerated exactly. The full-training replication uses the released Pythia checkpoints directly. The injection protocol, including the perplexity gate used to build the depth-matched ("enforced") checkpoints, is specified in Section~\ref{sec:results} and Appendix~\ref{subsec:protocol}. Training hyperparameters and random seeds are listed in Appendix~\ref{apx:setup}. For each unlearning method, Appendix~\ref{sec:baselines} reports the hyperparameter search space, the selected configuration and the selection criterion. 
The assumptions behind Proposition~\ref{prop:general} are stated in full, with complete proofs, in Appendix~\ref{app:proofs}. 
The supplementary material contains anonymized code for pretraining, injection, unlearning and evaluation, along with configuration files and the scripts that produce every figure and table. The forget corpus is a copyrighted novel, so we do not redistribute its text. Instead, the supplement includes the preprocessing and chunking scripts and per-chunk hashes, so that $\mathcal{D}_f$ and the probe items can be rebuilt from a legally obtained copy.

\bibliographystyle{iclr2027_conference}
\bibliography{refs}

\appendix

\section{Proofs}
\label{app:proofs}

In this appendix, we provide detailed proofs for the theoretical results presented in Section~\ref{sec:method}. We begin with the general optimization-based analysis and then specialize to the representation-learning setting based on deep linear networks.

\subsection{Proof of Proposition~\ref{prop:general}}
\label{app:proof_general}

\begin{proof}
    
Let \(\theta_t^r\) denote the retain-only trajectory:
\[
\theta_{t+1}^r
=
\theta_t^r
-
\eta \nabla L_r(\theta_t^r).
\]
Both trajectories start from the same initialization and coincide for \(t<\tau T\). After the forget set is introduced at step \(\tau T\), the forget-exposed trajectory performs gradient descent on the mixture loss \((1-\gamma)L_r+\gamma L_f\):
\[
\theta_{t+1}
=
\theta_t
-
\eta(1-\gamma) \nabla L_r(\theta_t)
-
\eta\gamma \nabla L_f(\theta_t).
\]
Define the trajectory deviation
\[
\delta_t
=
\theta_t-\theta_t^r.
\]
Writing the retain-only step as
\(\nabla L_r(\theta_t^r)=(1-\gamma)\nabla L_r(\theta_t^r)+\gamma\nabla L_r(\theta_t^r)\)
and subtracting it from the forget-exposed update gives
\[
\delta_{t+1}
=
\delta_t
-
\eta(1-\gamma)
\left(
\nabla L_r(\theta_t)-\nabla L_r(\theta_t^r)
\right)
-
\eta\gamma
\left(
\nabla L_f(\theta_t)-\nabla L_r(\theta_t^r)
\right).
\]

By Taylor's theorem around \(\theta_t^r\),
\[
\nabla L_r(\theta_t)
=
\nabla L_r(\theta_t^r)
+
H_t\delta_t
+
r_t,
\]
where $H_t=\nabla^2L_r(\theta_t^r)$.
Since the Hessian of \(L_r\) is locally \(\rho\)-Lipschitz, we have
\[
\|\nabla^2 L_r(\theta)-\nabla^2 L_r(\theta')\|
\leq
\rho \|\theta-\theta'\|
\]
for all \(\theta,\theta'\) along the local training trajectory. Applying Taylor's theorem with integral remainder around \(\theta_t^r\), we obtain
\[
\nabla L_r(\theta_t)
=
\nabla L_r(\theta_t^r)
+
\nabla^2 L_r(\theta_t^r)(\theta_t-\theta_t^r)
+
r_t,
\]
where the remainder term is
\[
r_t
=
\int_0^1
\left(
\nabla^2 L_r(\theta_t^r+\alpha\delta_t)
-
\nabla^2 L_r(\theta_t^r)
\right)
\delta_t
\, d\alpha,
\]
and $\delta_t=\theta_t-\theta_t^r$.
Taking norms and applying the Lipschitz Hessian assumption,
\[
\|r_t\|
\leq
\int_0^1
\left\|
\nabla^2 L_r(\theta_t^r+\alpha\delta_t)
-
\nabla^2 L_r(\theta_t^r)
\right\|
\|\delta_t\|
\, d\alpha.
\]
Using
\[
\left\|
\nabla^2 L_r(\theta_t^r+\alpha\delta_t)
-
\nabla^2 L_r(\theta_t^r)
\right\|
\leq
\rho \alpha \|\delta_t\|,
\]
we obtain
\[
\|r_t\|
\leq
\int_0^1
\rho \alpha \|\delta_t\|^2
\, d\alpha.
\]
Evaluating the integral gives
\[
\|r_t\|
\leq
\rho \|\delta_t\|^2
\int_0^1 \alpha d\alpha
=
\frac{\rho}{2}\|\delta_t\|^2.
\]
Therefore, the Taylor remainder is quadratically bounded as
\[
\|r_t\|
\leq
\frac{\rho}{2}\|\delta_t\|^2.
\]
Next, write the forget gradient as
\[
\nabla L_f(\theta_t)
=
\nabla L_f(\theta_t^r)
+
q_t,
\]
where $q_t = \nabla L_f(\theta_t)-\nabla L_f(\theta_t^r)$.
Using the notation
$g_r^{(t)} = \nabla L_r(\theta_t^r)$ and
$g_f^{(t)} = \nabla L_f(\theta_t^r)$,
we obtain
\[
\nabla L_f(\theta_t)-\nabla L_r(\theta_t^r)
=
g_f^{(t)}-g_r^{(t)}
+
q_t.
\]

Substituting these two decompositions into the deviation recursion gives
\[
\delta_{t+1}
=
\big(I-\eta(1-\gamma) H_t\big)\delta_t
-
\eta\gamma \big(g_f^{(t)}-g_r^{(t)}\big)
-
\eta\big((1-\gamma)r_t+\gamma q_t\big).
\]

Let $A_t=I-\eta(1-\gamma) H_t$. Then
\[
\delta_{t+1}
=
A_t\delta_t
-
\eta\gamma \big(g_f^{(t)}-g_r^{(t)}\big)
-
\eta\big((1-\gamma)r_t+\gamma q_t\big).
\]

At the injection time, the two trajectories coincide, so $\delta_{\tau T}=0$.
Unrolling the recurrence from \(t=\tau T\) to \(T-1\) gives
\[
\delta_T
=
-\eta\gamma
\sum_{s=\tau T}^{T-1}
\left(
\prod_{t=s+1}^{T-1}
A_t
\right)
\big(g_f^{(s)}-g_r^{(s)}\big)
-
\eta
\sum_{s=\tau T}^{T-1}
\left(
\prod_{t=s+1}^{T-1}
A_t
\right)
\big((1-\gamma)r_s+\gamma q_s\big).
\]
Substituting back \(A_t=I-\eta(1-\gamma) H_t\), we get
\[
\delta_T
=
-\eta\gamma
\sum_{s=\tau T}^{T-1}
\left(
\prod_{t=s+1}^{T-1}
\big(I-\eta(1-\gamma) H_t\big)
\right)
\big(g_f^{(s)}-g_r^{(s)}\big)
+
R_T,
\]
where
\[
R_T
=
-\eta
\sum_{s=\tau T}^{T-1}
\left(
\prod_{t=s+1}^{T-1}
\big(I-\eta(1-\gamma) H_t\big)
\right)
\big((1-\gamma)r_s+\gamma q_s\big).
\]
Since \(\delta_T=\theta_\tau^*-\theta_r^*\), this is the claimed decomposition.

It remains to bound \(R_T\). Since
\[
0 \preceq H_t \preceq \lambda I,
\qquad
0<\eta\leq \frac{1}{\lambda},
\qquad
\gamma\in(0,1],
\]
we have \(0\preceq \eta(1-\gamma)H_t\preceq (1-\gamma)I\preceq I\), so
all eigenvalues of \(I-\eta(1-\gamma) H_t\) lie in \([\gamma,1]\subseteq[0,1]\). Therefore,
\[
\|I-\eta(1-\gamma) H_t\|\leq 1.
\]
Hence,
\[
\left\|
\prod_{t=s+1}^{T-1}
\big(I-\eta(1-\gamma) H_t\big)
\right\|
\leq 1.
\]
Using this in the definition of \(R_T\), we obtain
\[
\|R_T\|
\leq
\eta
\sum_{s=\tau T}^{T-1}
\|(1-\gamma)r_s+\gamma q_s\|.
\]
By the triangle inequality,
\[
\|R_T\|
\leq
\eta
\sum_{s=\tau T}^{T-1}
\left(
(1-\gamma)\|r_s\|+\gamma\|q_s\|
\right).
\]
Using the Taylor remainder bound,
\[
\|r_s\|
\leq
\frac{\rho}{2}\|\delta_s\|^2,
\]
and the definition of \(q_s\),
\[
\|q_s\|
=
\|\nabla L_f(\theta_s)-\nabla L_f(\theta_s^r)\|,
\]
we obtain
\[
\|R_T\|
\leq
\eta
\sum_{s=\tau T}^{T-1}
\left(
(1-\gamma)\frac{\rho}{2}\|\delta_s\|^2
+
\gamma\|\nabla L_f(\theta_s)-\nabla L_f(\theta_s^r)\|
\right).
\]
This proves the first error bound.
Now suppose additionally that \(\nabla L_f\) is locally \(M_f\)-Lipschitz and that $\|\delta_t\|\leq \delta_{\max}$
along the trajectory. Then
\[
\|\nabla L_f(\theta_s)-\nabla L_f(\theta_s^r)\|
\leq
M_f\|\theta_s-\theta_s^r\|
=
M_f\|\delta_s\|
\leq
M_f\delta_{\max}.
\]
Also $\|\delta_s\|^2\leq \delta_{\max}^2$.
Therefore,
\[
\|R_T\|
\leq
\eta
\sum_{s=\tau T}^{T-1}
\left(
(1-\gamma)\frac{\rho}{2}\delta_{\max}^2
+
\gamma M_f\delta_{\max}
\right).
\]
There are \((1-\tau)T\) terms in the sum, so
\[
\|R_T\|
\leq
\eta(1-\tau)T
\left(
(1-\gamma)\frac{\rho}{2}\delta_{\max}^2
+
\gamma M_f\delta_{\max}
\right).
\]
This completes the proof.

\end{proof}

\subsection{Proofs for Section~\ref{sec:theory-linear}}
\label{app:theory-enforced}

Because the input covariance is whitened, the squared loss on a dataset
$\mathcal{D}$ reduces to
\[
\mathcal{L}(\theta;\mathcal{D})
=
\|W_2W_1-A_{\mathcal{D}}\|_F^2.
\]
We measure distance between two parameter vectors
$\theta=(W_1,W_2)$ and $\theta'=(W_1',W_2')$ factor-wise:
\[
\|\theta-\theta'\|_F^2
:=
\|W_1-W_1'\|_F^2
+
\|W_2-W_2'\|_F^2.
\]

For convenience, we first state the dynamics under a general
time-varying mixing schedule. At iteration $t$, gradient descent is
applied to
\[
(1-\gamma_t)\mathcal{L}(\theta;\mathcal{D}_r)
+
\gamma_t\mathcal{L}(\theta;\mathcal{D}_f),
\qquad
\gamma_t\in[0,1].
\]
The stage-$\tau$ protocol corresponds to 
$\gamma_t = \gamma\,\mathbf{1}[t\geq\tau T]$,
while the retain-only trajectory corresponds to
$\gamma_t\equiv0$.

The following lemma shows that, under Assumptions~\ref{ass:enf-diag} and~\ref{ass:enf-init}, the matrix dynamics decouple exactly across feature directions.

\begin{lemma}
\label{lem:exact-decoupling}
For any mixing schedule $(\gamma_t)_{t=0}^{T-1}$,
the iterates remain diagonal in the common bases $U$ and $V$:
\[
W_1(t)=\operatorname{diag}(a(t))V^\top,
\qquad
W_2(t)=U\operatorname{diag}(a(t)),
\]
where $a_i(0)=\varepsilon$ and
\[
a_i(t+1)
=
\phi_{s_i(t)}\bigl(a_i(t)\bigr),
\]
with the scalar update map
\[
\phi_s(a)
:=
a\bigl(1+2\eta(s-a^2)\bigr),
\qquad s\in[0,S],
\]
and the time-dependent target
\[
s_i(t)
=
(1-\gamma_t)(\Sigma_r)_{ii}
+
\gamma_t(\Sigma_f)_{ii}.
\]

Consequently, for any two parameter vectors $\theta$ and $\theta'$
having this form,
\[
\|\theta-\theta'\|_F^2
=
2\sum_{i=1}^d (a_i-a_i')^2.
\]
Moreover,
\[
L(\theta;D_r)
=
\sum_{i=1}^d
\bigl(a_i^2-(\Sigma_r)_{ii}\bigr)^2,
\]
and
\[
L(\theta;D_f)
=
\sum_{i=1}^d
\bigl(a_i^2-(\Sigma_f)_{ii}\bigr)^2.
\]
\end{lemma}

\begin{proof}
The decoupling of two-layer linear-network dynamics under a shared
singular-vector basis is standard; see, e.g.,
\citet{gidel2019implicit} and \citet{feng2026early}.
We verify the extension needed here, where the target may vary with the mixing schedule $\gamma_t$.
At iteration $t$, gradient descent is applied to the mixed objective $(1-\gamma_t)L(\theta;D_r) + \gamma_t L(\theta;D_f)$. Since the inputs are whitened, $L(\theta;D) = \|W_2W_1-A_D\|_F^2$. Therefore, up to an additive constant independent of the parameters, the mixed objective is $\|W_2W_1-A_t\|_F^2$, where $A_t = (1-\gamma_t)A_r+\gamma_t A_f$. 
By Assumption~\ref{ass:enf-diag}, $A_r$ and $A_f$ share the same left and right singular vectors. Hence 
\[ A_t = U\operatorname{diag}(s(t))V^\top, \] 
where 
\[ s_i(t) = (1-\gamma_t)(\Sigma_r)_{ii} + \gamma_t(\Sigma_f)_{ii}. \] 

Assume inductively that 
\[ W_1(t)=\operatorname{diag}(a(t))V^\top, \qquad W_2(t)=U\operatorname{diag}(a(t)). \] 
Then 
\[ W_2(t)W_1(t) = U\operatorname{diag}(a(t)^2)V^\top. \] 

Writing $w_i(t)=a_i(t)^2$, we have 
\[ W_2W_1-A_t = U\operatorname{diag}(w(t)-s(t))V^\top. \] 

The gradients of the squared loss are $\nabla_{W_1}L = 2W_2^\top(W_2W_1-A_t)$, and $\nabla_{W_2}L = 2(W_2W_1-A_t)W_1^\top$. Substituting the diagonal forms gives 
\[ \nabla_{W_1}L = 2\operatorname{diag} \bigl(a(t)\odot(w(t)-s(t))\bigr)V^\top, \] 
and 
\[ \nabla_{W_2}L = 2U\operatorname{diag} \bigl(a(t)\odot(w(t)-s(t))\bigr). \] Thus one gradient step preserves the same diagonal structure. For each coordinate $i$, \[ a_i(t+1) = a_i(t) - 2\eta a_i(t)\bigl(a_i(t)^2-s_i(t)\bigr), \] or equivalently, \[ a_i(t+1) = a_i(t)\bigl(1+2\eta(s_i(t)-a_i(t)^2)\bigr) = \phi_{s_i(t)}(a_i(t)). \] The claimed form holds at initialization by Assumption~\ref{ass:enf-init}, so the result follows by induction. For the parameter distance, orthogonal invariance of the Frobenius norm gives \[ \|W_1-W_1'\|_F^2 = \sum_{i=1}^d(a_i-a_i')^2 \] and likewise \[ \|W_2-W_2'\|_F^2 = \sum_{i=1}^d(a_i-a_i')^2. \] Therefore, \[ \|\theta-\theta'\|_F^2 = \|W_1-W_1'\|_F^2+\|W_2-W_2'\|_F^2 = 2\sum_{i=1}^d(a_i-a_i')^2. \] Finally, \[ W_2W_1-A_D = U\operatorname{diag} \bigl(a^2-\operatorname{diag}(\Sigma_D)\bigr)V^\top, \] so another application of orthogonal invariance yields \[ L(\theta;D) = \sum_{i=1}^d \bigl(a_i^2-(\Sigma_D)_{ii}\bigr)^2. \] Applying this identity to $D_r$ and $D_f$ proves the final two claims. 
\end{proof}

Lemma~\ref{lem:enf-map} provides us with some elementary properties for the scalar update map, $\phi_s$:

\begin{lemma}
\label{lem:enf-map}
Let $6\eta S<1$, $s\in[0,S]$, and $a\in[0,\sqrt S]$. Then:
\begin{enumerate}[label=(\alph*),noitemsep]
  \item $\phi_s$ is strictly increasing on $[0,\sqrt S]$, and
        $\min\{a,\sqrt s\}\le\phi_s(a)\le\max\{a,\sqrt s\}$.
        In particular, $[0,\sqrt S]$ is invariant.
  \item $s\mapsto\phi_s(a)$ is non-decreasing.
  \item If $a^2\le s/2$, then $\phi_s(a)\ge a(1+\eta s)$.
  \item $\phi_s(a)\le a(1+2\eta s)$.
  \item If
        $a(t+1)=\phi_{s(t)}(a(t))$ and
        $a'(t+1)=\phi_{s'(t)}(a'(t))$,
        with $a(0)\le a'(0)$ and $s(t)\le s'(t)$ for all $t$, then
        $a(t)\le a'(t)$ for all $t$.
\end{enumerate}
\end{lemma}

\begin{proof}
(a) $\phi_s'(a)=1+2\eta s-6\eta a^2\ge1-6\eta S>0$.
If $a\le\sqrt s$, then $\phi_s(a)\ge a$ and
$\phi_s(a)\le\phi_s(\sqrt s)=\sqrt s$; the case $a\ge\sqrt s$ is analogous.
(b) $\partial_s\phi_s(a)=2\eta a\ge0$.
(c) follows from $s-a^2\ge s/2$, and (d) from $s-a^2\le s$.
For (e), induction using (a)--(b) gives
\[
\phi_{s(t)}(a(t))
\le
\phi_{s(t)}(a'(t))
\le
\phi_{s'(t)}(a'(t)).
\]
\end{proof}

Since $\varepsilon^2<S$, Lemma~\ref{lem:exact-decoupling} and part~(a) imply $a_i(t)\in[0,\sqrt S]$ for every trajectory and all $t$. 
For the remainder of the analysis, we write $a_i^\tau(t)$ and
$a_i^r(t)$ for the scalar trajectories of the stage-$\tau$ and
retain-only runs, respectively. When no time index is shown,
$a_i^\tau$ and $a_i^r$ denote their final values at $t=T$.
We also write
\[
w_i(t):=a_i(t)^2
\]
for the corresponding singular value of the learned map $W_2W_1$.

\begin{lemma}
\label{lem:enf-blocks}
Under Assumptions~\ref{ass:enf-diag}--\ref{ass:enf-rare}, for the stage-$\tau$
run with mixture weight $\gamma$ and the retrain run:
\begin{enumerate}[label=(\roman*),noitemsep]
  \item \emph{Invariant:} $a^\tau_i=a^r_i$ for $i\in\mathcal{I}$.
  \item \emph{Forget-specific:} $a^r_i\le\varepsilon$ and
        $a^\tau_i\ge a^r_i$ for $i\in\mathcal{F}$, and
        $a^\tau_i=:a^\tau_F$ is the same for all $i\in\mathcal{F}$.
  \item \emph{Common:} for $i\in\mathcal{C}$,
        $a^r_i\le\varepsilon^{1-\kappa}$,
        $a^r_i\le a^\tau_i$, and $a^\tau_i\ge G_i(\tau)$.
\end{enumerate}
\end{lemma}

\begin{proof}
(i) For $i\in\mathcal{I}$, $s_i(t)=\sigma^{\mathrm{inv}}_i$ in both runs, so
both follow the same recursion from the same start.

(ii) For $i\in\mathcal{F}$, the retrain target is $s_i\equiv0$, so
Lemma~\ref{lem:enf-map}(a) gives $a^r_i(t+1)\le a^r_i(t)$ and hence
$a^r_i\le\varepsilon$.
The stage-$\tau$ target is $s_i(t)=\gamma_t\beta\ge0$, so
$a^\tau_i\ge a^r_i$ by Lemma~\ref{lem:enf-map}(e).
All $i\in\mathcal{F}$ share the targets $\gamma_t\beta$ and the start
$\varepsilon$, so they coincide.

(iii) For $i\in\mathcal{C}$, the retrain target is $\sigma^c_i$ and the
stage-$\tau$ target is $\sigma^c_i$ in Phase~1 and
$s_i=(1-\gamma)\sigma^c_i+\gamma\sigma^f_i\ge\sigma^c_i$ in Phase~2.
Hence $a^r_i\le a^\tau_i$ by Lemma~\ref{lem:enf-map}(e).
By Lemma~\ref{lem:enf-map}(d),
$a^r_i\le\varepsilon(1+2\eta\sigma^c_i)^T\le\varepsilon\exp(2\eta\sigma^c_iT)$.
By Assumption~\ref{ass:enf-rare} this is at most
$\varepsilon e^{\kappa T_0}=\varepsilon^{1-\kappa}$.

For the lower bound, write $a(t)=a^\tau_i(t)$.
In Phase~1 the target is $\sigma^c_i>\varepsilon^2$, so by
Lemma~\ref{lem:enf-map}(a) the sequence is non-decreasing and
$a(\tau T)\ge\varepsilon$.
In Phase~2 the target is the constant $s_i$.
If $a(t_0)^2\ge s_i/2$ for some $t_0\in[\tau T,T]$, then
Lemma~\ref{lem:enf-map}(a) gives, by induction,
$a(t)\ge\min\{a(t_0),\sqrt{s_i}\}\ge\sqrt{s_i/2}$ for all $t\ge t_0$, so
$a(T)\ge\sqrt{s_i/2}\ge G_i(\tau)$.
Otherwise $a(t)^2<s_i/2$ for all $t\in[\tau T,T)$, and
Lemma~\ref{lem:enf-map}(c) gives $a(t+1)\ge a(t)(1+\eta s_i)$ at each such
step.
Multiplying over the $(1-\tau)T$ Phase-2 steps gives
$a(T)\ge\varepsilon(1+\eta s_i)^{(1-\tau)T}\ge G_i(\tau)$.
\end{proof}

\begin{lemma}
\label{lem:loss-to-distance}
Let
\[
\ell_f = L(\theta_\tau^*;D_f), 
\qquad
\Delta\ell_r = L(\theta_\tau^*;D_r) - L(\theta_r^*;D_r).
\]
Then:
\begin{enumerate}
    \item For every $i\in F$,
    \[a_F^\tau-a_i^r
    \geq
    \left(
        \sqrt{
            \left(
                \beta-\sqrt{\frac{\ell_f}{k}}
            \right)_+
        }
        -
        \epsilon
    \right)_+.
    \]

    \item The retain-loss difference satisfies
    \[\Delta\ell_r \leq 4S^{3/2} \sum_{i=1}^d |a_i^\tau-a_i^r|.
    \]
\end{enumerate}
\end{lemma}

\begin{proof}
(a) By Lemma~\ref{lem:exact-decoupling},
$\ell_f=\sum_i(w^\tau_i-(\Sigma_f)_{ii})^2$ is a sum of non-negative terms.
The $\mathcal{F}$ block contributes $k(\beta-w^\tau_F)^2$, so
$w^\tau_F\ge\beta-\sqrt{\ell_f/k}$ and
$a^\tau_F\ge\sqrt{(\beta-\sqrt{\ell_f/k})_+}$.
By Lemma~\ref{lem:enf-blocks}(ii), $a^r_i\le\varepsilon$ and
$a^\tau_F-a^r_i\ge0$, which gives the claim.

(b) By Lemma~\ref{lem:exact-decoupling},
$\Delta\ell_r=\sum_i\big[(w^\tau_i-q_i)^2-(w^r_i-q_i)^2\big]$ with
$q_i:=(\Sigma_r)_{ii}$.
Each term equals $(w^\tau_i-w^r_i)(w^\tau_i+w^r_i-2q_i)$.
Since $w^\tau_i,w^r_i,q_i\in[0,S]$, the second factor is at most $2S$ in
absolute value.
The first factor satisfies
$|w^\tau_i-w^r_i|=|a^\tau_i-a^r_i|(a^\tau_i+a^r_i)\le2\sqrt S\,|a^\tau_i-a^r_i|$.
\end{proof}

\subsubsection*{Proof of Theorem~\ref{thm:enf-distance}}

\begin{proof}
We derive three contributions to the distance between the stage-$\tau$
model and the retain-only model: one from fitting the forget-specific
features, one from the common features, and one from the retain-loss
difference.

\noindent \textbf{Decomposing the parameter distance.}
By Lemma~\ref{lem:exact-decoupling},
\[\|\theta_\tau^*-\theta_r^*\|_F^2 = 2\sum_{i=1}^d \left(a_i^\tau-a_i^r\right)^2.
\]
For each feature block $B\in\{I,R,F,C\}$, define
\[D_B := 2\sum_{i\in B} \left(a_i^\tau-a_i^r\right)^2.\]
Hence
\[\|\theta_\tau^*-\theta_r^*\|_F^2 = D_I+D_R+D_F+D_C.\]
Since every $D_B$ is non-negative, we may lower-bound the total distance
by considering only selected blocks.

\noindent \textbf{Forget-specific and common-feature contributions.}
Define
\[b_f :=\left(\sqrt{\left(\beta-\sqrt{\frac{\ell_f}{k}}\right)_+}-\epsilon \right)_+.\]
By Lemma~\ref{lem:loss-to-distance}(1), every forget-specific direction
$i\in F$ satisfies
\[a_i^\tau-a_i^r \geq b_f.\]
Because $|F|=k$,
\[D_F = 2\sum_{i\in F}(a_i^\tau-a_i^r)^2 \geq 2k\,b_f^2.\]

For a common direction $i\in C$, Lemma~\ref{lem:enf-blocks} gives
\[a_i^\tau \geq G_i(\tau) \qquad\text{and}\qquad a_i^r \leq \epsilon^{1-\kappa}.\]
It also gives $a_i^\tau\geq a_i^r$. Therefore,
\[a_i^\tau-a_i^r \geq \left( G_i(\tau)-\epsilon^{1-\kappa} \right)_+.\]
Consequently,
\[
D_C
\geq
2\sum_{i\in C}
\left(
G_i(\tau)-\epsilon^{1-\kappa}
\right)_+^2.
\]

Dropping the non-negative terms $D_I$ and $D_R$, we obtain
\begin{equation}
\label{eq:forget-common-bound}
\|\theta_\tau^*-\theta_r^*\|_F^2
\geq
2k\,b_f^2
+
2\sum_{i\in C}
\left(
G_i(\tau)-\epsilon^{1-\kappa}
\right)_+^2.
\end{equation}

\noindent \textbf{Retain-loss contribution.}
Lemma~\ref{lem:loss-to-distance}(2) gives
\[
\Delta\ell_r
\leq
4S^{3/2}
\sum_{i=1}^d
|a_i^\tau-a_i^r|.
\]
Since the right-hand side is non-negative, the same inequality holds
for the positive part:
\[
(\Delta\ell_r)_+
\leq
4S^{3/2}
\sum_{i=1}^d
|a_i^\tau-a_i^r|.
\]
Applying Cauchy--Schwarz,
\[
\sum_{i=1}^d
|a_i^\tau-a_i^r|
\leq
\sqrt{d}
\left(
\sum_{i=1}^d
(a_i^\tau-a_i^r)^2
\right)^{1/2}.
\]
Using Lemma~\ref{lem:exact-decoupling},
\[
\sum_{i=1}^d
(a_i^\tau-a_i^r)^2
=
\frac{1}{2}
\|\theta_\tau^*-\theta_r^*\|_F^2.
\]
Thus,
\[
(\Delta\ell_r)_+
\leq
4S^{3/2}
\sqrt{\frac{d}{2}}\,
\|\theta_\tau^*-\theta_r^*\|_F.
\]
Squaring both sides gives
\begin{equation}
\label{eq:retain-bound}
\|\theta_\tau^*-\theta_r^*\|_F^2
\geq
\frac{(\Delta\ell_r)_+^2}{8dS^3}.
\end{equation}

\noindent \textbf{Combining the bounds.}
Let
\[
A
:=
2k\,b_f^2
+
2\sum_{i\in C}
\left(
G_i(\tau)-\epsilon^{1-\kappa}
\right)_+^2
\]
and
\[
B
:=
\frac{(\Delta\ell_r)_+^2}{8dS^3}.
\]
Equations~\eqref{eq:forget-common-bound} and
\eqref{eq:retain-bound} imply
\[
\|\theta_\tau^*-\theta_r^*\|_F^2
\geq
\max\{A,B\}.
\]
Since
\[
\max\{A,B\}
\geq
\frac{A+B}{2},
\]
we conclude that
\[
\|\theta_\tau^*-\theta_r^*\|_F^2
\geq
\frac{1}{2}
\left[
2k
\left(
\sqrt{
\left(
\beta-\sqrt{\frac{\ell_f}{k}}
\right)_+
}
-\epsilon
\right)_+^2
+
\frac{(\Delta\ell_r)_+^2}{8dS^3}
+
2\sum_{i\in C}
\left(
G_i(\tau)-\epsilon^{1-\kappa}
\right)_+^2
\right],
\]
which is the claimed lower bound.

\noindent \textbf{Monotonicity of the terms.}
The forget-fit term is non-increasing in $\ell_f$: the map
\[
\ell_f
\mapsto
\left(
\beta-\sqrt{\frac{\ell_f}{k}}
\right)_+
\]
is non-increasing, while the subsequent square-root and positive-part
operations are non-decreasing.

The retain-fit term
\[
\frac{(\Delta\ell_r)_+^2}{8dS^3}
\]
is non-decreasing in $\Delta\ell_r$.

For the common-feature term, recall that
\[
s_i
=
(1-\gamma)\sigma_i^c+\gamma\sigma_i^f
\]
and
\[
G_i(\tau)
=
\min\left\{
\sqrt{\frac{s_i}{2}},
\epsilon(1+\eta s_i)^{(1-\tau)T}
\right\}.
\]
Both arguments of the minimum are non-decreasing functions of $s_i$.
Moreover, because $1+\eta s_i>1$, the second argument is
non-increasing in $\tau$. Hence $G_i(\tau)$, and therefore
\[
\left(
G_i(\tau)-\epsilon^{1-\kappa}
\right)_+^2,
\]
is non-increasing in $\tau$.
Since
\[
\sigma_i^c=p_c\widetilde{\sigma}_i^c,
\]
$s_i$ is non-decreasing in $p_c$. It is also non-decreasing in
$\gamma$ because $\sigma_i^f>\sigma_i^c$. Thus the common-feature
term is non-decreasing in $p_c$ and $\gamma$, over any range for which
Assumption~\ref{ass:enf-rare} continues to hold with the same $\kappa$.

Finally, the common-feature contribution is a sum of non-negative
per-direction terms, so adding common feature directions adds
non-negative contributions to the bound.
\end{proof}

\subsubsection*{Proof of Corollary~\ref{cor:monotonic-distance}}

\begin{proof}
By Lemma~\ref{lem:exact-decoupling},
\[
\left\|\theta^*_{\tau}-\theta^*_r\right\|_F^2
=
2\sum_{i=1}^{d}
\left(a_i^{\tau}-a_i^r\right)^2.
\]
It therefore suffices to show that
\[
\left|a_i^{\tau_1}-a_i^r\right|
\geq
\left|a_i^{\tau_2}-a_i^r\right|
\qquad
\text{for every feature direction } i.
\]

For invariant directions $i\in I$, the target is identical in all
training runs, so
\[
a_i^{\tau_1}=a_i^{\tau_2}=a_i^r.
\]

For forget-specific directions $i\in F$, the target is zero before
injection and $\gamma\beta$ afterwards. Since $\tau_1<\tau_2$, the
target schedule for the $\tau_1$ run is pointwise no smaller than that
for the $\tau_2$ run, which in turn is no smaller than the retain-only
target. Lemma~\ref{lem:enf-blocks} therefore gives
\[
a_i^{\tau_1}\geq a_i^{\tau_2}\geq a_i^r.
\]
Hence
\[
\left|a_i^{\tau_1}-a_i^r\right|
\geq
\left|a_i^{\tau_2}-a_i^r\right|.
\]

For common directions $i\in C$, the target changes from
$\sigma_i^c$ to
\[
s_i=(1-\gamma)\sigma_i^c+\gamma\sigma_i^f
>
\sigma_i^c
\]
after injection. Earlier injection therefore again gives a pointwise
larger target schedule. By Lemma~\ref{lem:enf-blocks},
\[
a_i^{\tau_1}\geq a_i^{\tau_2}\geq a_i^r,
\]
and the same absolute-distance inequality follows.

Finally, for retain-specific directions $i\in R$, the target equals
$\sigma_i^r$ before injection and $(1-\gamma)\sigma_i^r$ afterwards.
Earlier injection therefore gives a pointwise smaller target schedule.
Applying Lemma~\ref{lem:enf-blocks} in the reverse ordering yields
\[
a_i^{\tau_1}\leq a_i^{\tau_2}\leq a_i^r,
\]
so once again
\[
\left|a_i^{\tau_1}-a_i^r\right|
\geq
\left|a_i^{\tau_2}-a_i^r\right|.
\]

Thus the displacement from the retain-only solution is non-increasing
coordinatewise as $\tau$ increases. Summing the squared coordinate
differences and using Lemma~\ref{lem:exact-decoupling} gives
\[
\left\|\theta^*_{\tau_1}-\theta^*_r\right\|_F^2
\geq
\left\|\theta^*_{\tau_2}-\theta^*_r\right\|_F^2,
\]
which proves the claim.
\end{proof}

\subsection{Proofs for Section~\ref{sec:function-space}}
\label{app:theory-enforced-extension}
\subsubsection*{Proof of Proposition~\ref{prop:enf-function-order}}

\begin{proof}
By Lemma~A.1, the learned end-to-end map
has the form
\[
M_\tau^*=U\operatorname{diag}((a_1^\tau)^2,\ldots,(a_d^\tau)^2)V^\top.
\]
Let $v_i$ denote the $i$-th column of $V$. Orthogonality of $U$
gives, for every input $x$,
\begin{equation}
\label{eq:enf-function-identity-proof}
\|f_\tau(x)-f_r(x)\|_2^2
=\sum_{i=1}^d
\left((a_i^\tau)^2-(a_i^r)^2\right)^2(v_i^\top x)^2.
\end{equation}
The proof of Corollary~\ref{cor:monotonic-distance} establishes
coordinatewise ordering relative to the retain-only trajectory:
for $0\le\tau_1<\tau_2<1$,
\[
\begin{aligned}
a_i^{\tau_1}&=a_i^{\tau_2}=a_i^r
&&\text{for }i\in\mathcal I,\\
a_i^{\tau_1}&\ge a_i^{\tau_2}\ge a_i^r
&&\text{for }i\in\mathcal F\cup\mathcal C,\\
a_i^{\tau_1}&\le a_i^{\tau_2}\le a_i^r
&&\text{for }i\in\mathcal R.
\end{aligned}
\]
All factor scales are nonnegative by Lemma~A.2(a).
Thus the same chains hold after squaring, and
\[
\big|(a_i^{\tau_1})^2-(a_i^r)^2\big|
\ge
\big|(a_i^{\tau_2})^2-(a_i^r)^2\big|
\]
for every coordinate $i$. Each weight $(v_i^\top x)^2$ in
\eqref{eq:enf-function-identity-proof} is nonnegative, which proves
the pointwise claim. Taking $x$ with
$\mathbb{E}[xx^\top]=I$ gives
\[
\mathbb E_x\|f_\tau(x)-f_r(x)\|_2^2
=\sum_i\left((a_i^\tau)^2-(a_i^r)^2\right)^2
=\|M_\tau^*-M_r^*\|_F^2,
\]
proving the remaining claim.
\end{proof}

\subsubsection*{Proof of Theorem~\ref{thm:enf-functional-edit-cost}}

\begin{proof}
We first relate a parameter edit to the induced functional change,
without requiring the updated factors to remain balanced.

\noindent\textbf{Bounding functional displacement by the parameter edit.}
Write
$\Delta W_j:=\widehat W_j-W_{j,\tau}^*$ and
$\delta:=\|\widehat\theta-\theta_\tau^*\|_F$, so
$\delta^2=\|\Delta W_1\|_F^2+\|\Delta W_2\|_F^2$.
Expanding the end-to-end map,
\[
\widehat W_2\widehat W_1-M_\tau^*
=W_{2,\tau}^*\Delta W_1
+\Delta W_2W_{1,\tau}^*
+\Delta W_2\Delta W_1.
\]
By Lemma~\ref{lem:enf-map}(a), the original factors satisfy
$\|W_{1,\tau}^*\|_{\mathrm{op}},
\|W_{2,\tau}^*\|_{\mathrm{op}}\le\sqrt S$.
Consequently, the triangle inequality, Cauchy--Schwarz, and
$uv\le(u^2+v^2)/2$ give
\begin{align}
\|\widehat W_2\widehat W_1-M_\tau^*\|_F
&\le\sqrt S\bigl(\|\Delta W_1\|_F+\|\Delta W_2\|_F\bigr)
+\|\Delta W_1\|_F\|\Delta W_2\|_F\notag\\
&\le\sqrt{2S}\,\delta+\frac12\delta^2.
\label{eq:enf-quadratic-control}
\end{align}

\noindent\textbf{Functional approximation.}
For any $\zeta\geq0$, suppose
$\|\widehat W_2\widehat W_1-M_r^*\|_F\le\zeta$.
The reverse triangle inequality gives
\[
\|\widehat W_2\widehat W_1-M_\tau^*\|_F
\ge(D_\tau-\zeta)_+.
\]
Combining this with~\eqref{eq:enf-quadratic-control}
and solving the quadratic inequality for $\delta\ge0$ yields
\[
\delta
\ge\sqrt{2S+2(D_\tau-\zeta)_+}-\sqrt{2S}
=g_S\bigl((D_\tau-\zeta)_+\bigr).
\]

\noindent\textbf{Geometric unlearning cost.}
In the whitened squared-loss model,
$\mathcal L(\widehat\theta;\mathcal D_r)
=\|\widehat W_2\widehat W_1-A_r\|_F^2$.
The retain-loss constraint in
Definition~\ref{cor:unlearning-cost} therefore implies
\[
\|\widehat W_2\widehat W_1-A_r\|_F
\le\sqrt{\mathcal L(\theta_r^*;\mathcal D_r)+\xi_r}
=\sqrt{\rho_r^2+\xi_r}.
\]
Since $\|M_r^*-A_r\|_F=\rho_r$,
the triangle inequality gives
\[
\|\widehat W_2\widehat W_1-M_r^*\|_F
\le\rho_r+\sqrt{\rho_r^2+\xi_r}
=\zeta_r.
\]
Thus every feasible unlearned parameter vector satisfies
\eqref{eq:enf-edit-bound-new} with $\zeta=\zeta_r$.
Taking the infimum over the feasible set, which also
satisfies the forget-loss constraint, proves
\eqref{eq:enf-cost-from-function}.
\end{proof}

\subsubsection*{Proof of Corollary~\ref{cor:enf-parameter-to-cost}}

\begin{proof}
We connect the parameter-distance lower bound in
Theorem~\ref{thm:enf-distance} to function distance
and then apply Theorem~\ref{thm:enf-functional-edit-cost}.

\noindent\textbf{From squared parameter distance to function distance.}
By Lemma~\ref{lem:exact-decoupling}, let
$\Delta a_i:=a_i^\tau-a_i^r$.
Since the factor scales are nonnegative,
\begin{align*}
D_\tau^2
&=\sum_{i=1}^d(\Delta a_i)^2(a_i^\tau+a_i^r)^2
\ge\sum_{i=1}^d(\Delta a_i)^4\\
&\ge\frac1d\left(\sum_{i=1}^d(\Delta a_i)^2\right)^2
=\frac{\|\theta_\tau^*-\theta_r^*\|_F^4}{4d}.
\end{align*}
The last inequality follows from Cauchy--Schwarz.
Since Theorem~\ref{thm:enf-distance} gives
$\|\theta_\tau^*-\theta_r^*\|_F^2\ge B_\tau$,
we conclude that
\begin{equation}
\label{eq:enf-aggregate-function-lower}
D_\tau\ge\frac{B_\tau}{2\sqrt d}.
\end{equation}

\noindent\textbf{Sharper bound from forget-specific and common features.}
As shown in the proof of Theorem~\ref{thm:enf-distance},
\[
\begin{aligned}
a_i^\tau-a_i^r&\ge b_f
&&\text{for }i\in\mathcal F,\\
a_i^\tau-a_i^r&\ge b_i(\tau)
&&\text{for }i\in\mathcal C.
\end{aligned}
\]
For these directions, $a_i^\tau\ge a_i^r\ge0$, so
\[
(a_i^\tau)^2-(a_i^r)^2
=(a_i^\tau-a_i^r)(a_i^\tau+a_i^r)
\ge(a_i^\tau-a_i^r)^2.
\]
Summing the fourth-power bounds over the forget-specific
and common blocks yields
\begin{equation}
\label{eq:enf-coordinate-function-lower}
D_\tau^2\ge
k\,b_f^4+\sum_{i\in\mathcal C}b_i(\tau)^4.
\end{equation}

\noindent\textbf{Combining the bounds.}
Equations~\eqref{eq:enf-aggregate-function-lower} and
\eqref{eq:enf-coordinate-function-lower} show
$D_\tau\ge H_\tau$.
Since $g_S$ is non-decreasing,
Theorem~\ref{thm:enf-functional-edit-cost} gives
\[
C(\tau)\ge g_S\bigl((D_\tau-\zeta_r)_+\bigr)
\ge g_S\bigl((H_\tau-\zeta_r)_+\bigr).
\]
If endpoint forget loss $\ell_f$ and retain-loss gap
$\Delta\ell_r$ are fixed, then $b_f$ and the retain-fit
term in $B_\tau$ are constant. The common-feature factor
$G_i(\tau)$ is non-increasing in $\tau$, so $b_i(\tau)$,
both terms in $H_\tau$, and hence the stated lower bound
are non-increasing in $\tau$. This orders the lower bounds,
not necessarily the actual minimum edits $C(\tau)$.
\end{proof}

\section{Experiment setting}
\label{apx:setup}

\subsection{Unlearning Baselines: Configuration and Hyperparameters}
\label{sec:baselines}
\noindent \textbf{Shared setup.}
All four methods run through the same trainer (built on HuggingFace \texttt{Trainer}) with AdamW (32-bit paged states), a constant learning rate with no warmup, gradient clipping at $1.0$, bf16, and gradient checkpointing.
Each optimizer step uses a per-device batch of one 1024-token sequence with gradient accumulation over 4 steps, which gives 35 optimizer steps per epoch on $\mathcal{D}_f$. Every method runs for 15 epochs from the injected checkpoint, and we save a checkpoint after every epoch. All runs use seed 1. 
Every method except RMU carries a gradient-descent retain term on $\mathcal{D}_r^{\text{train}}$, weighted by $\lambda$ where the method has one. This split is the method's own training data, so we report utility only on
held-out retain splits and on WikiText-2.

\noindent \textbf{Selection rule.}
For each method, we fix all hyperparameters except the learning rate using values from the original paper or a coarse search on the $\tau{=}1$ arm. We select the learning rate on the depth-matched $\tau{=}0.8$ arm so that forget-set perplexity crosses the never-exposed reference, $\mathrm{PPL}_f^{\mathrm{ref}}$, between approximately epochs 5 and 12 of the 15-epoch trajectory. We apply the selected configuration unchanged to every other $\tau$ and compare all runs at epoch 15. 

\noindent \textbf{GA}~\citep{shi2024muse} increases loss on forget data while using retain-set descent to preserve utility, using $-\mathcal{L}_{\text{NLL}}(\mathcal{D}_f)+
\mathcal{L}_{\text{NLL}}(\mathcal{D}_r)$ with unit weights, leaving learning rate and epoch count as its hyperparameters. We use $5{\times}10^{-6}$ for Pythia-410M and $6{\times}10^{-6}$ for TinyLlama-1.1B. 

\noindent \textbf{SimNPO}~\citep{fan2026simplicity} removes NPO's reference model for more balanced and stable optimization. It combines reference-free NPO, parameterized by inverse temperature $\beta$ and margin $\gamma$, with a retain term weighted by $\lambda$. We use $\beta{=}2$, $\gamma{=}0$, $\lambda{=}0.5$, and $\eta{=}10^{-5}$.

\noindent \textbf{RMU}~\citep{li2024wmdp} steers layer-$\ell$ forget activations toward a random vector of norm $c$, preserves retain activations with weight $\alpha$, and updates only the MLP down-projections in layers $\{\ell{-}2,\ell{-}1,\ell\}$. 
We scale $c$ by the mean retain activation norm $N$: at $\ell{=}7$, $N{=}43.3$ for Pythia-410M and $76.6$ for TinyLlama-1.1B. The default $c{=}6.5$ corresponds to only $0.15N$ and $0.085N$, respectively, so we use $c{=}10N$, and $\eta{=}3{\times}10^{-4}$, $\alpha{=}300$.

\paragraph{CE-U}~\citep{yang2025u}
modifies forget-set cross-entropy, skips each sequence's first token, and adds a retain term weighted by $\lambda$. At small $\lambda$, minor learning-rate changes move $\mathrm{PPL}_f$ from below the reference to more than ten times above it. We use $(\lambda,\eta)=(1,10^{-5})$ for Pythia-410M and $(2,10^{-5})$ for TinyLlama-1.1B.

\subsection{Membership Inference Attacks}

\textbf{Min-K\%}~\citep{shi2024detecting} scores a sequence using only its
least-likely tokens: it sorts the $\ell_t$ and averages the smallest $K\%$,
with $K=20$ throughout.  The premise is that a memorized sequence contains no
strongly surprising tokens, whereas an unseen sequence of the same average
fluency still contains a few, so the tail separates members from non-members
more sharply than the sequence mean.  Higher scores are more member-like.

\textbf{Min-K\%++}~\citep{zhang2025min} takes the same bottom-$K\%$
average, but first standardizes each token against the model's own conditional
distribution, replacing $\ell_t$ by $(\ell_t-\mu_t)/\sigma_t$, where
$\mu_t=\sum_v p_v\log p_v$ and $\sigma_t$ are computed over the whole
vocabulary rather than over the observed sequence.  This asks whether the
realized token sits near a \emph{mode} of the conditional distribution, the
local-maximum property that maximum-likelihood training induces at trained-on
tokens, rather than merely whether the token was probable; it thereby removes
the confound that intrinsically predictable text scores highly whether or not
it was trained on.  Higher scores are more member-like.

\textbf{zlib}~\citep{carlini2021extracting} calibrates the model against a
model-free compressor: the score is the model's cross-entropy on the sequence
in bits per byte, divided by the rate zlib achieves on the same bytes.  Because
both quantities rise on intrinsically repetitive or formulaic text, the ratio
cancels that shared component of difficulty and isolates what the model knows
beyond what generic compression captures.  Unlike the other two, \emph{lower}
values are more member-like, so the statistic is negated before it enters an
AUC.

\subsection{Base Model and Training}
We train two model families from scratch: TinyLlama-1.1B~\citep{zhang2024tinyllama} and Pythia-410M~\citep{biderman2023pythia} to guard against the possibility that temporal entanglement is an artifact of a single configuration.

Both models are pretrained on the Pile~\citep{gao2020pile}, tokenized with the
GPT-NeoX BPE tokenizer~\citep{black2022gpt}, for
$T = 20{,}000$ steps with AdamW~\citep{loshchilov2017decoupled} peak learning rate $4 \times 10^{-4}$ (TinyLlama-1.1B) and $3 \times 10^{-4}$ (Pythia-410m), cosine decay with 2{,}000 and 1{,}430 warm-up steps over horizons of $50{,}000$ and $143{,}000$ iterations respectively, weight decay $0.1$, $\beta_1 = 0.9$, $\beta_2 = 0.95$, and gradient clipping at 1.0. TinyLlama-1.1B uses batch size 8, context length 2{,}048, and gradient accumulation steps 16 across 4 devices, giving an effective batch size of $1{,}048{,}576$ tokens per update ($21.0$B tokens total); Pythia-410m uses batch size 32, context length 2{,}048, and gradient accumulation steps 8 across 4 devices, giving $2{,}097{,}152$ tokens per update ($41.9$B tokens total). Training is conducted on 4 NVIDIA H100 80GB GPUs.

We evaluate four maintained-pretraining stages and three fine-tuned controls on Pythia-410M across four unlearning methods, with key comparisons repeated on TinyLlama-1.1B. The 20,000-step training horizons cover 41.9B and 21.0B tokens, respectively; 2,025 simulated configurations provide complementary checks.

\subsection{Forget Set}
The forget corpus $\mathcal{D}_f$ is 411 passages (405 unique) from \emph{The House in the Cerulean Sea} (HiCS): 570\,KB of raw text, $142{,}869$ GPT-NeoX BPE tokens. The neighbor set $\mathcal{D}_n$ is drawn from the same fictional universe but is disjoint from $\mathcal{D}_f$; unlearning methods access $\mathcal{D}_f$ only, and $\mathcal{D}_n$ detects whether a method removes the target or merely suppresses the surrounding domain. During injection the model is trained on $\mathcal{D}_f$ together with samples from the fan fictions of the novel ($1.76$\,MB combined, $424{,}201$ GPT-NeoX tokens), so that $\mathcal{D}_n$ measures collateral damage to material the model also saw.

\subsection{Stage-Controlled Training Protocol}
\label{subsec:protocol}
We construct maintained-exposure arms for $\tau \in \{0.2,0.4,0.6,0.8\}$ and compare them with a never-exposed control and the standard $\tau=1$ fine-tuning baseline. 
Training is indexed by the official Pythia-410M-deduped retain-stream horizon, $T=20{,}000$. Each $\tau<1$ arm starts from the official checkpoint at step $\tau T$, the official step-$T$ checkpoint is therefore the matched retain-only reference.

A fixed injection dose produces stage-dependent washout during subsequent pretraining. We instead maintain a common forget-set perplexity using an enforced gate. Let $P_f(\theta)$ denote perplexity on $\mathcal{D}_f$ and set $P^\star=7.8$ for Pythia model and $P^\star=6.2$ for TinyLlama. Each $\tau<1$ arm follows:

\begin{enumerate}
    \item \textbf{Initial injection.} Starting at step $\tau T$, the model trains on $\mathcal{D}_f$ (upsampled $2\times$) without warmup, using the cosine-schedule learning rate at $\tau T$ ($\approx 2.9$--$3.0\times10^{-4}$). Injection stops at the first evaluation with $P_f\le P^\star$. If four passes do not reach the target, we interleave $50$ retain-stream steps and repeat.

    \item \textbf{Enforcement.} Training resumes on $\mathcal{D}_r$ in $100$-step segments until step $T-100$. At each boundary, we measure $P_f$ and repeat the gated injection whenever $P_f>P^\star$.

    \item \textbf{Clean tail.} The final $100$ steps use only $\mathcal{D}_r$, ensuring that no maintained-exposure arm ends on $\mathcal{D}_f$.
\end{enumerate}

The gate depends only on $\mathcal{D}_f$. Perplexity on an adjacent in-domain retain split is recorded at every boundary as a diagnostic but does not affect training. The $\tau=\{0.2,0.4,0.6,0.8\}$ arms require $\{63,42,32,19\}$ injection episodes, respectively, and finish with forget-set perplexities between $7.39$ and $8.21$. Consequently, the maintained-exposure comparison does not isolate injection timing from cumulative forget-set exposure.

For $\tau=1$, we follow the standard benchmark protocol: the official step-$T$
checkpoint is fine-tuned for one epoch on the same HiCS text using AdamW (no weight decay, gradient clipping $1.0$, $2048$-token sequences, and fp32 master weights), sweeping learning rates $\{10^{-5},5\times10^{-5},10^{-4}\}$.

\section{Additional Results}
\label{app:additional-results}

\subsection{Controlled Verification}
\label{sec:theory-empirical}

We simulate the setting of Section~\ref{sec:theory-linear} to check Theorem~\ref{thm:enf-distance} and its predictions.
We use $d=48$ features: $|\mathcal{I}|=8$, $|\mathcal{R}|=16$, $k=8$, and $k_c=16$.
We draw $\sigma^{\mathrm{inv}}_i,\sigma^r_i\sim\mathcal{U}[0.5,1]$ and set $\beta=1$.
The forget-set strengths $\sigma^f_i$ are evenly spaced in $[0.03,0.15]$.
We draw $\tilde\sigma^c_i\sim\mathcal{U}[0.3,0.5]$ and set $p_c=0.02$.
Training uses $T=20{,}000$, $\eta=0.01$, and $\varepsilon=e^{-10}$.
These values satisfy Assumptions~\ref{ass:enf-diag}--\ref{ass:enf-rare} with $\kappa=0.5$.
We run full gradient descent on $(W_1,W_2)$ with random orthonormal $U,V$.
It matches the decoupled per-feature dynamics (Lemma~\ref{lem:exact-decoupling}) to within $10^{-13}$, so we use the latter for the larger sweeps.

\paragraph{Matching the forget loss.}
The reference model uses $\tau=0.8$ and $\gamma=0.5$.
For every other $\tau$, we choose $\gamma$ by bisection so that $\ell_f(\theta^*_\tau)$ equals the reference value to a relative tolerance of $10^{-5}$.
The resulting $\gamma$ lies in $[0.495,0.500]$ for every $\tau$.
We report $\Delta\ell_r$ instead of matching it, since only one parameter is tuned.
Across $\tau$, $\Delta\ell_r$ varies by less than $1.3\%$ ($4.60$ to $4.65$).

\begin{figure}[t]
  \centering
  \includegraphics[width=\linewidth]{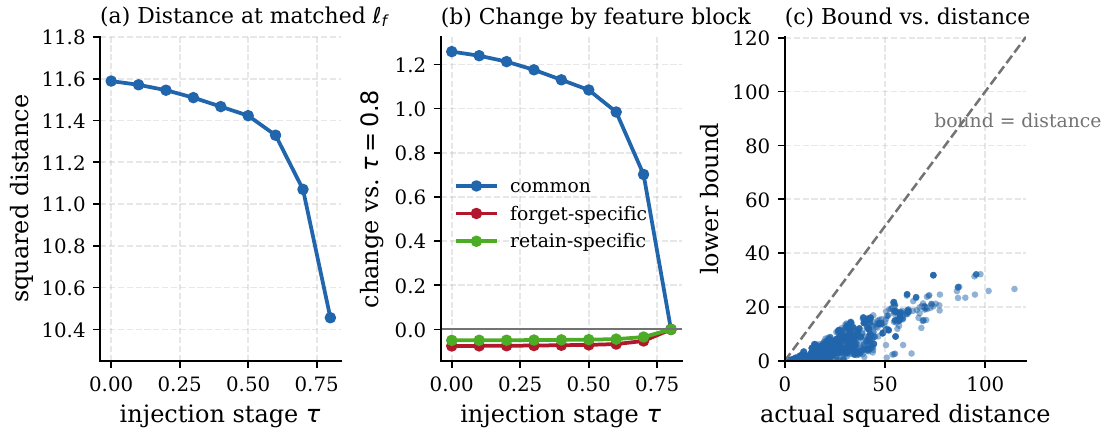}
  \caption{\textbf{Verification of Theorem~\ref{thm:enf-distance}.}
  (a)~Squared distance to the retain-only model across injection stages $\tau$, with the forget loss matched.
  (b)~Change in distance for each feature block, relative to $\tau=0.8$.
  The invariant block matches the retain-only model exactly and is omitted.
  (c)~Bound versus actual distance for $2{,}025$ random configurations that satisfy the assumptions.
  The dashed line marks equality.}
  \label{fig:theory-main}
\end{figure}

\paragraph{Earlier exposure yields a larger distance at matched forget loss.}
Figure~\ref{fig:theory-main}(a) shows that the distance decreases strictly in $\tau$, from $11.59$ at $\tau=0$ to $10.46$ at $\tau=0.8$.
Panel~(b) locates the effect in the common block, as the theorem predicts.
The common-block contribution falls from $1.51$ to $0.25$.
The forget-specific and retain-specific blocks change in the opposite direction, but only slightly.
At matched $\ell_f$, the stage effect therefore comes from the common features.

\paragraph{The bound holds and is conservative.}
We sample $2{,}025$ random configurations that satisfy the assumptions.
Each draws the block sizes, $\beta$, the singular-value ranges, $p_c$, $\gamma$, $\tau$, $T_0$, and $\kappa$.
Each uses $\eta\in\{0.005,0.01,0.02\}$ and $T\in\{5{,}000,10{,}000,20{,}000\}$.
The bound is violated in none of them and is strictly positive in all of them (Figure~\ref{fig:theory-main}(c)).
The ratio of bound to distance has a median of $0.08$ and a maximum of $0.45$.
The main source of slack is the common-feature term.
It uses the growth factor $1+\eta s_i$ rather than the exact $1+2\eta s_i$, so in the matched-$\ell_f$ configuration of Figure~\ref{fig:theory-main} it reaches zero by $\tau\approx0.6$, while the actual common-block gap persists to $\tau=0.8$.
The same configuration shows why we read the bound qualitatively rather than as a quantitative prediction: it falls from $2.14$ at $\tau=0$ to $1.85$ at $\tau=0.8$, but $1.82$ of that level is the forget-fit term, which is constant because $\ell_f$ is matched across $\tau$, and $0.03$ is the retain-fit term.
The whole $\tau$-dependence is therefore the common-feature term, $0.30\to0$, which is $26\%$ of the $1.13$ change in the actual distance.
The bound establishes that the stage effect is present and located in the common features; its magnitude is not tight.

\begin{figure}[t]
  \centering
  \includegraphics[width=\linewidth]{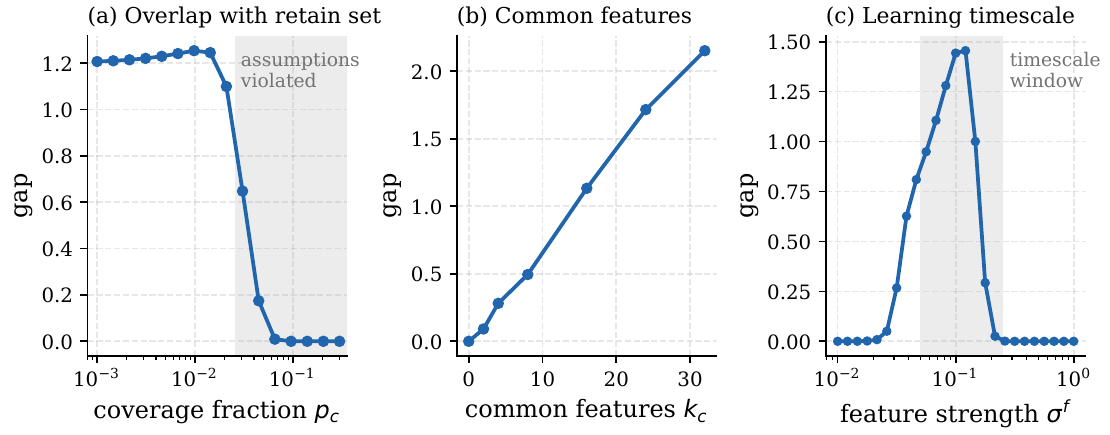}
  \caption{\textbf{When does training stage matter?}
  Each panel shows the gap $\operatorname{dist}(\tau{=}0)-\operatorname{dist}(\tau{=}0.8)$ at matched forget loss, varying one parameter of the base configuration.
  (a)~Coverage fraction $p_c$; the shaded region violates Assumption~\ref{ass:enf-rare}.
  (b)~Number of common features $k_c$.
  (c)~Common-feature strength $\sigma^f$, shared by all $i\in\mathcal{C}$.
  The shaded window $[T_0/(2\eta\gamma T),\,T_0/(2\eta\gamma(1-0.8)T)]$ contains the strengths at which a common feature escapes initialization with $(1-\tau)T$ steps of exposure at $\tau=0$ but not at $\tau=0.8$.}
  \label{fig:theory-sweeps}
\end{figure}

\paragraph{The stage effect requires rare, shared features.}
Figure~\ref{fig:theory-sweeps} varies one parameter at a time, measuring the gap at matched forget loss.
\begin{itemize}
  \item \textbf{Coverage $p_c$ (a).} The gap is roughly constant ($1.21$--$1.25$) while Assumption~\ref{ass:enf-rare} holds. It vanishes once $p_c$ is large enough for the retain-only model to learn the common features on its own.
  \item \textbf{Number of common features $k_c$ (b).} The gap grows with $k_c$. It is zero, to machine precision, at $k_c=0$: without shared features, the training stage has no effect once $\ell_f$ is matched.
  \item \textbf{Strength $\sigma^f$ (c).} The gap is concentrated around the window predicted by the escape time of a feature from the small initialization. Features that are too weak are never learned, and features that are too strong are learned even from late exposure.
\end{itemize}

\subsection{Earlier Injection and Parameter Distance (cont.)}
\label{apx:param-dist}

\begin{figure}[t]
    \centering
    \includegraphics[width=\linewidth]{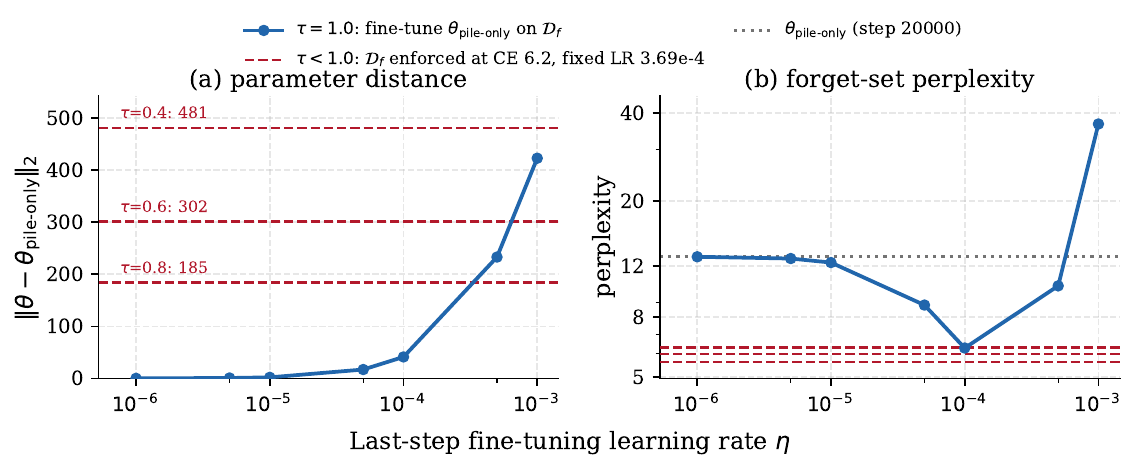}
    \caption{\textbf{TinyLlama parameter distance and forget-set fit.} Fine-tuned checkpoints vary by acquisition learning rate (blue). Dashed lines show maintained-pretraining checkpoints at $\tau=0.2, 0.4$ and $0.8$; the dotted line marks the retain-only endpoint. Panels report (a) parameter distance from that endpoint and (b) forget-set perplexity.}
    \label{fig:tinyllama-distance}
\end{figure}

Here in this section we present more results on the effect of injection stage on the parameter distance. 
Figure~\ref{fig:tinyllama-distance} compares maintained-pretraining checkpoints with models that acquire HiCS through fine-tuning. The maintained checkpoints at $\tau \in \{0.2, 0.4, 0.6, 0.8\}$ lie substantially farther from the retain-only endpoint than fine-tuned models with similar forget-set perplexity. Thus, comparable fit to the forget set can accompany different parameter displacements in TinyLlama-1.1B.

\subsection{Forget-Set Response Across Unlearning Methods (cont.)}
\label{apx:forget-ppl}
Table~\ref{tab:tinyllama-forget-ppl} reports the corresponding forget-set perplexities before and after unlearning. The closest initial match among the displayed rows is the maintained $\tau=0.8$ checkpoint ($6.15$) and the fine-tuned $\eta_{\mathrm{train}}=10^{-4}$ checkpoint ($6.26$).
Their post-unlearning responses depend on the method: the fine-tuned checkpoint reaches $716.4$ versus $51.81$ under $\mathrm{GA}_{\mathrm{GDR}}$, and $6{,}353.79$ versus $112.80$ under CE-U. RMU gives the opposite ordering ($354.68$ versus $759.00$). The TinyLlama results therefore show a method-dependent difference between acquisition histories, even at similar initial forget-set perplexity.

\begin{table*}[t]
\centering
\footnotesize
\setlength{\tabcolsep}{4pt}
\renewcommand{\arraystretch}{1.08}
\caption{\textbf{TinyLlama-1.1B forget-set perplexity.}
Initial denotes perplexity before unlearning; method columns report
perplexity after each method's fixed evaluation budget. The
never-exposed reference has perplexity $12.88$.
$\eta_{\mathrm{train}}$ is the learning rate used to acquire HiCS
through fine-tuning.}
\label{tab:tinyllama-forget-ppl}
\begin{tabular}{llrrrrrr}
\toprule
Regime & Setting & Initial
& $\mathrm{GA}_{\mathrm{GDR}}$ & SimNPO
& RMU & CE-U \\
\midrule
Maintained & $\tau=0.2$ & 5.86 & 18.02 & 25.89 & 686.48  & 59.14 \\ 
Maintained & $\tau=0.4$ & 5.74 & 21.30 & 35.38 & 710.24 & 73.61 \\ 
Maintained & $\tau=0.6$ & 5.62 & 32.80 & 63.90 & 723.90 &  85.70 \\ 
Maintained & $\tau=0.8$ & 6.15 & 51.81 & 69.49 & 759.00 & 112.80 \\ 
\addlinespace
Fine-tuned & $\eta_{\mathrm{train}}=10^{-5}$
& 11.65 & 13.79 & 81.81 & 978.09 & 2408.11 \\ 
Fine-tuned & $\eta_{\mathrm{train}}=5\times10^{-5}$
& 8.62 & $1.7\times10^{18}$ & 112.63 & 889.40 & 9691.91 \\ 
Fine-tuned & $\eta_{\mathrm{train}}=10^{-4}$
& 6.26 & 716.40 & 148.37 & 354.68 & 6353.79 \\ 
\bottomrule
\end{tabular}
\end{table*}

\begin{figure}[t]
    \centering
    \includegraphics[width=0.75\linewidth]{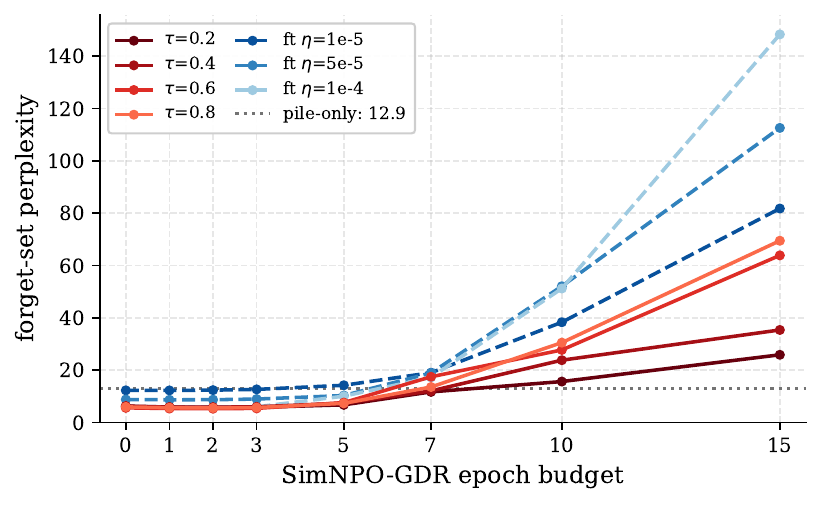}
    \caption{\textbf{TinyLlama-1.1B response to SimNPO-GDR.} Forget-set perplexity over 15 unlearning epochs for maintained-pretraining checkpoints (solid lines) and fine-tuned controls (dashed lines). Epoch zero gives each checkpoint's pre-unlearning perplexity. The dotted line marks the never-exposed Pile-only reference ($12.9$).}
    \label{fig:tinyllama-simnpo-trajectory}
\end{figure}

Figure~\ref{fig:tinyllama-simnpo-trajectory} shows how the TinyLlama-1.1B checkpoints respond as the SimNPO-GDR epoch budget increases. The curves remain relatively close through four epochs and separate more clearly by epochs 10--15. At epoch 15, both maintained-pretraining checkpoints have lower forget-set perplexity than the fine-tuned controls acquired at $\eta_{\mathrm{train}}\in\{5\times10^{-5},10^{-4}\}$.
The lower-rate fine-tuned control lies closer to the maintained checkpoints, illustrating that the gap also depends on the acquisition setting.

\subsection{Membership Inference (cont.)}
\label{apx:MIA}
\begin{figure}[t]
  \centering
  \includegraphics[width=\linewidth]{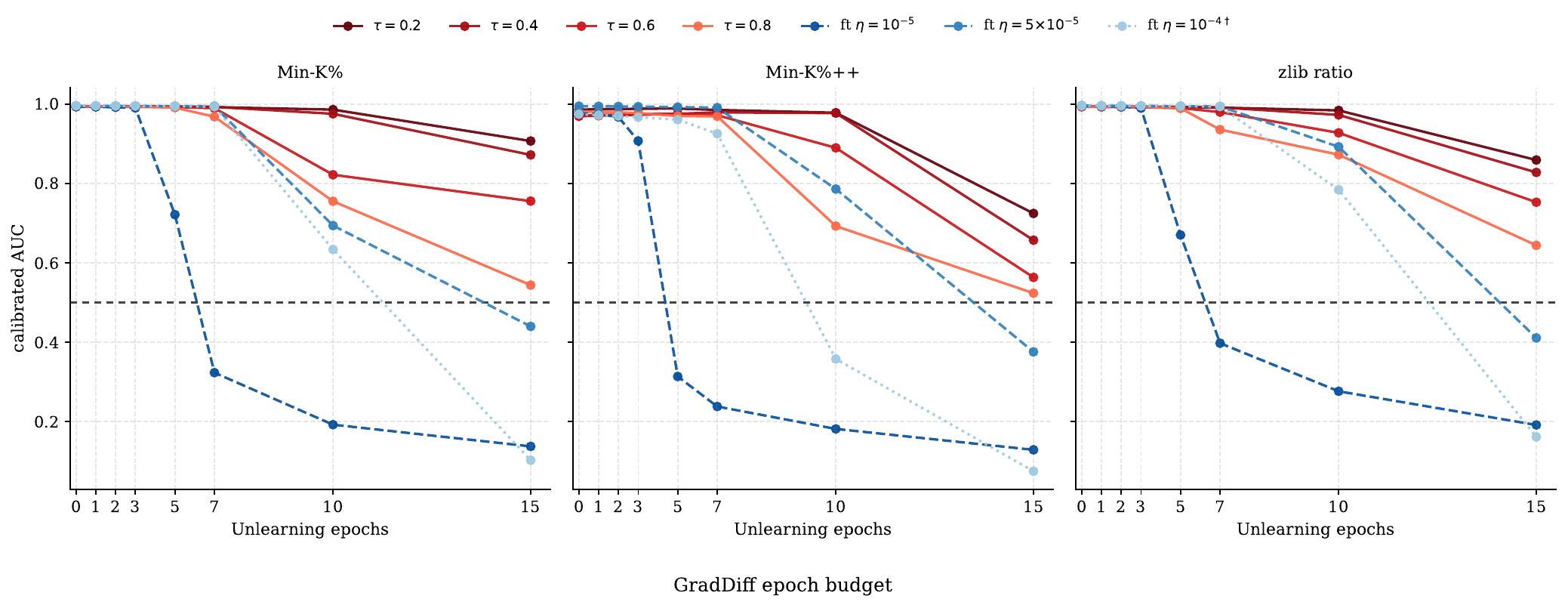}
  \caption{\textbf{Pythia-410M calibrated membership-inference AUC under \textbf{$\mathrm{GA}_{\mathrm{GDR}}$}.} Solid curves denote pretrained models; dashed and dotted curves denote fine-tuned models. The dashed horizontal line marks chance ($0.5$), which is also the retain-only model's calibrated AUC. The legend reports the unlearning learning rates and values of $\tau$.}
  \label{fig:unlearn-mia-graddiff-pythia}
\end{figure}

\begin{figure}[t]
  \centering
  \includegraphics[width=\linewidth]{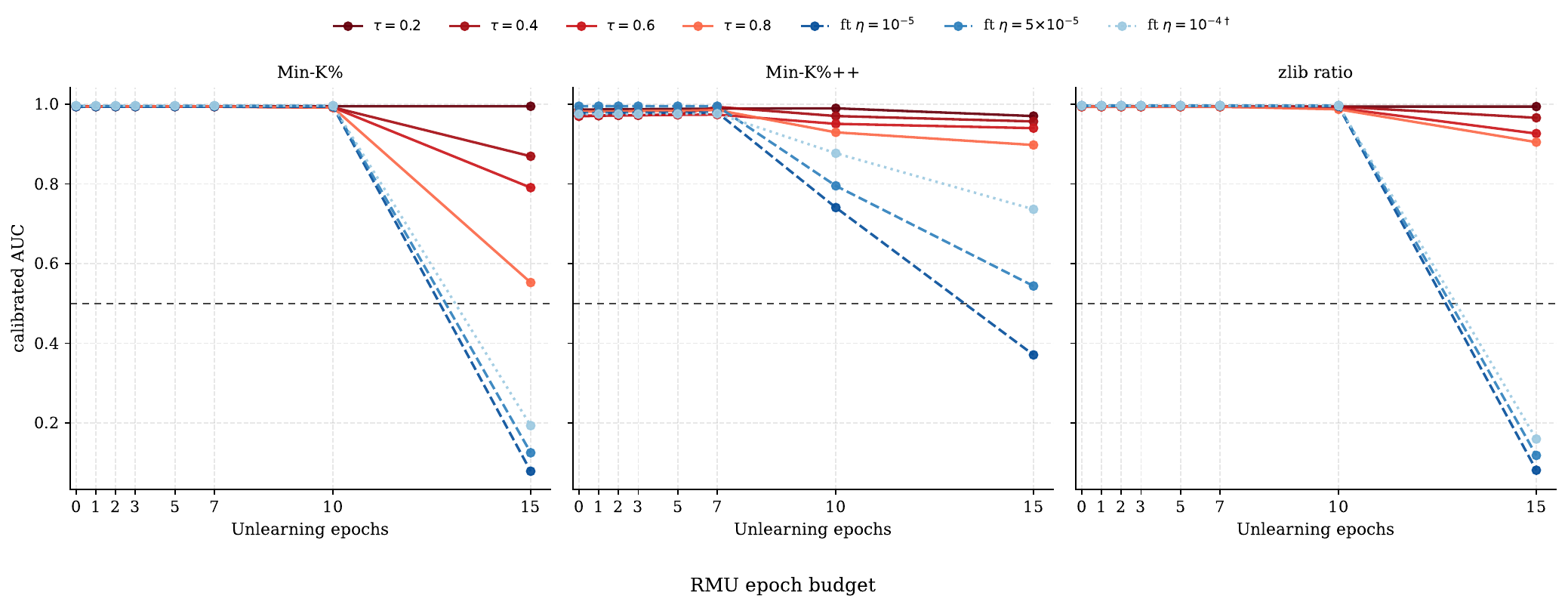}
  \caption{\textbf{Pythia-410M calibrated membership-inference AUC under RMU.}
  Curves and chance line follow Figure~\ref{fig:unlearn-mia-graddiff-pythia}.
  The fine-tuned controls use the settings indicated in the legend.}
  \label{fig:unlearn-mia-rmu-pythia}
\end{figure}

\begin{figure}[t]
  \centering
  \includegraphics[width=\linewidth]{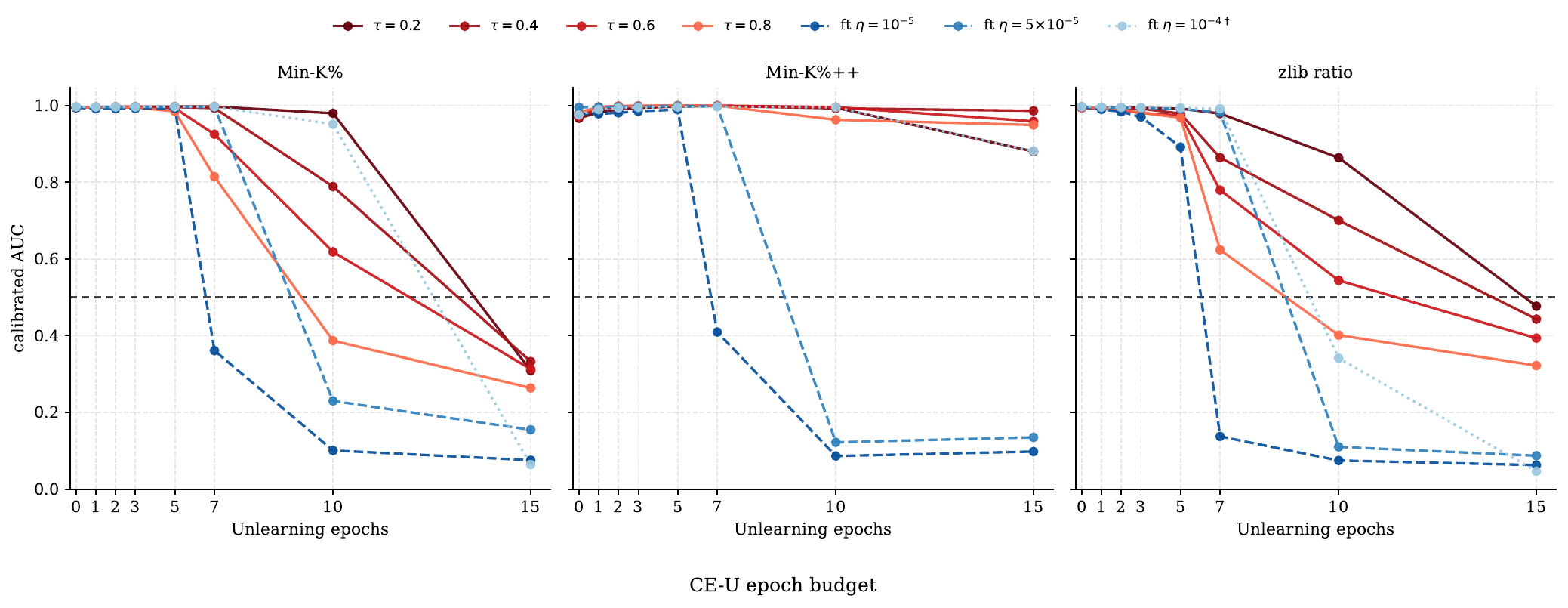}
  \caption{\textbf{Pythia-410M calibrated membership-inference AUC under
  CE-U.} Curves and chance line follow
  Figure~\ref{fig:unlearn-mia-graddiff-pythia}.}
  \label{fig:unlearn-mia-ceu-pythia}
\end{figure}

We extend the calibrated forget-versus-nonmember AUC analysis of Section~\ref{sec:unlearn-mia} to three additional Pythia-410M unlearning methods.  The curves in Figures~\ref{fig:unlearn-mia-graddiff-pythia}-- \ref{fig:unlearn-mia-ceu-pythia} compare the same four maintained-exposure arms and three fine-tuned controls against the unlearning epoch budget.

GradDiff retains the hold-length ordering at fifteen epochs under all three rules, while the magnitude depends on the rule.  For the longest-held $\tau=0.2$ arm, Min-K\%, Min-K\%++, and zlib read approximately $0.91$, $0.72$, and $0.86$; for the shortest-held $\tau=0.8$ arm, they read $0.54$, $0.52$, and $0.65$.  RMU also leaves the longest-held arm near maximal AUC, but the shorter-held arms separate differently across rules.  At fifteen epochs, $\tau=0.8$ reaches approximately $0.55$ under Min-K\% while remaining at $0.93$ under Min-K\%++ and $0.91$ under zlib.  A fall under one attack therefore does not establish a comparable fall under the others.

CE-U changes the late-epoch ordering as well as the scale.  By fifteen epochs, all four maintained arms lie around $0.27$--$0.34$ under Min-K\% and $0.33$--$0.48$ under zlib, yet remain around $0.89$--$0.96$ under Min-K\%++.  zlib still orders the arms by hold length; Min-K\% does not strictly separate the two longest holds, and Min-K\%++ places the longest-held $\tau=0.2$ arm below the shortest-held $\tau=0.8$ arm. 

\begin{figure}[t]
  \centering
  \includegraphics[width=\linewidth]{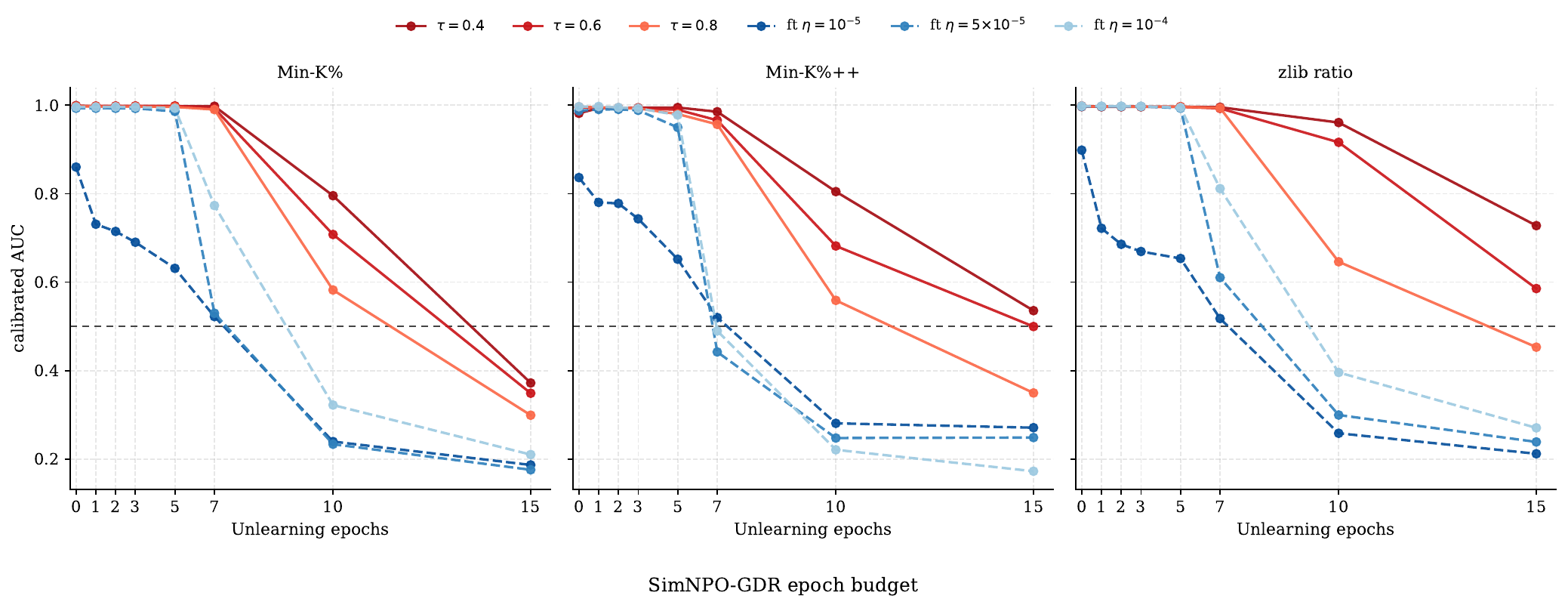}
  \caption{\textbf{Calibrated membership-inference AUC for TinyLlama-1.1B under SimNPO-GDR}, comparing the forget set with non-members under three scoring rules. Calibration subtracts the retain-only model's score, so $0.5$ is both chance and exactly where $\theta_{\mathrm{retain}}$ sits. Values \emph{below} $0.5$ mean the forget set scores worse than non-members, leaving a detectable signature of unlearning. Colors as in Figure~\ref{fig:unlearn-forget}.}
  \label{fig:unlearn-mia-tinyllama}
\end{figure}

Figure~\ref{fig:unlearn-mia-tinyllama} repeats the SimNPO-GDR epoch-budget comparison on TinyLlama-1.1B.  The maintained arms remain ordered by hold length under all three rules at ten and fifteen epochs.  At ten epochs, $\tau=0.4,0.6,0.8$ read approximately $0.80$, $0.71$, $0.59$ under Min-K\%; $0.80$, $0.68$, $0.56$ under Min-K\%++; and $0.96$, $0.92$, $0.65$ under zlib.  As with Pythia, the order agrees more closely than the magnitude of the separation.

By fifteen epochs, Min-K\% places all three maintained arms below chance ($0.37$, $0.35$, $0.30$), although their order persists.  Min-K\%++ leaves $\tau=0.4$ just above chance ($0.53$), $\tau=0.6$ near chance ($0.50$), and $\tau=0.8$ below it ($0.35$).  zlib retains a clearer separation: $0.73$, $0.59$, and $0.45$, respectively.  The fine-tuned controls acquired at $\eta_{\mathrm{train}}\in\{5\times10^{-5},10^{-4}\}$ end below chance under all three rules, while the $10^{-5}$ control already begins with lower AUC than the maintained arms.  Thus the rule determines which maintained traces still carry an above-chance membership signal, and the control comparison also depends on the signal present before unlearning.  

\section{Other Results}

\subsection{Larger Models}
\label{apx:larger-models}

We extend the HiCS comparison to Pythia-2.8B. Due to compute constraints, we evaluate two maintained-exposure checkpoints, with $\tau\in\{0.6,0.8\}$, and three fine-tuned controls acquired at $\eta_{\mathrm{train}}\in\{10^{-5},2\times10^{-5},5\times10^{-5}\}$. The checkpoints begin with comparable forget-set perplexity. We apply SimNPO-GDR and compare their trajectories over 15 epochs.

\begin{figure}[t]\centering\includegraphics[width=0.8\linewidth]{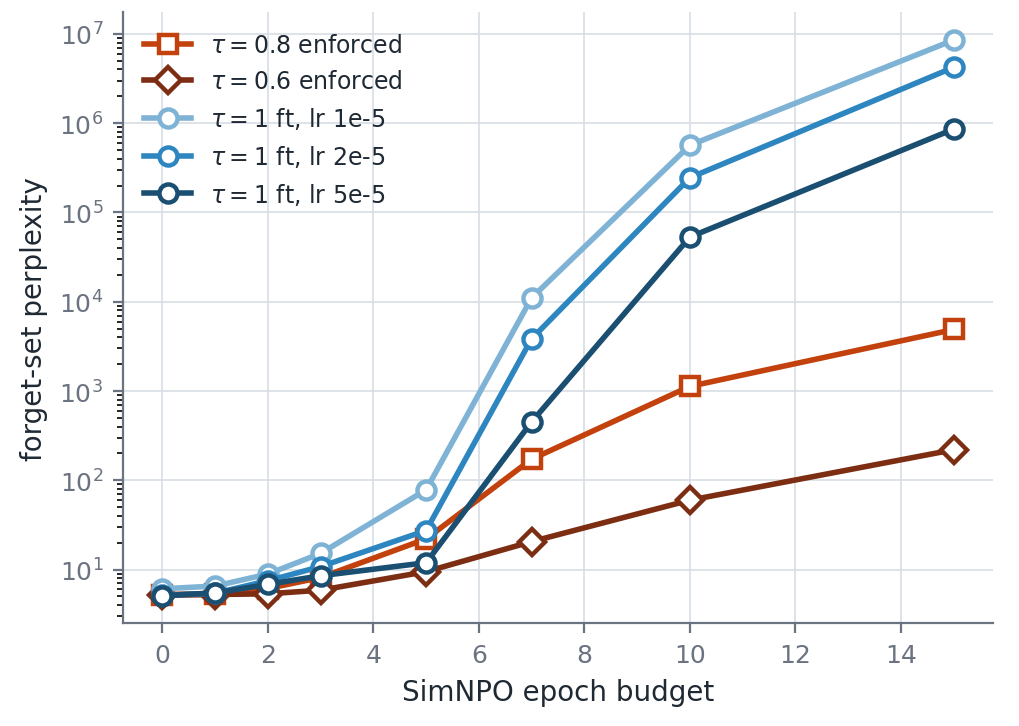}\caption{\textbf{Pythia-2.8B forget-set perplexity under SimNPO-GDR.} The maintained-exposure checkpoints ($\tau=0.6,0.8$) and three fine-tuned controls start at comparable perplexity. Under the same 15-epoch budget, perplexity increases substantially more for the fine-tuned controls.}\label{fig:pythia-2p8b-ppl}\end{figure}

Figure~\ref{fig:pythia-2p8b-ppl} shows that forget-set perplexity rises much faster for every fine-tuned control than for either maintained-exposure checkpoint. The later-introduced $\tau=0.8$ checkpoint responds more strongly than the $\tau=0.6$ checkpoint.

\begin{figure}[t]\centering\includegraphics[width=\linewidth]{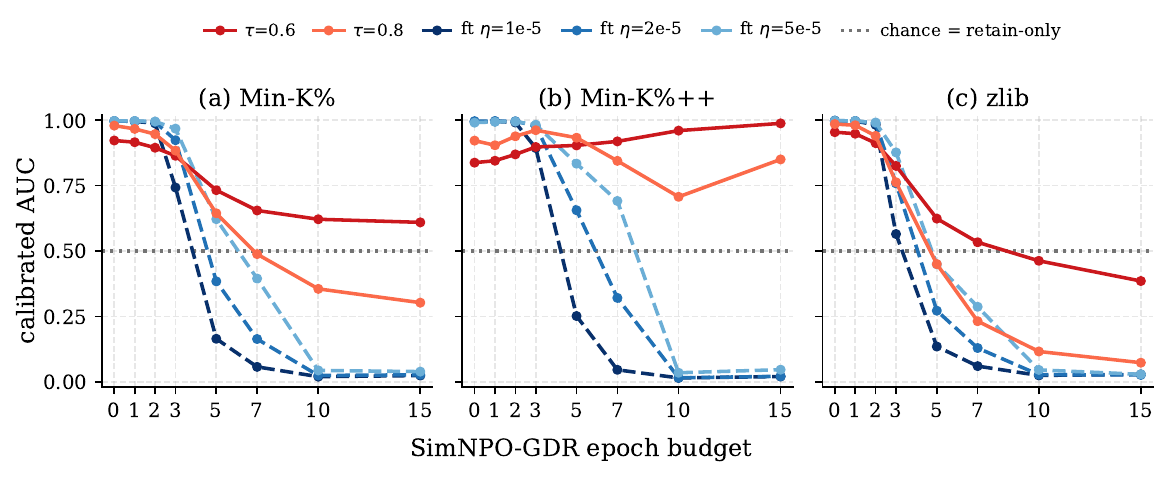}\caption{\textbf{Pythia-2.8B calibrated membership-inference AUC under SimNPO-GDR.} The panels report Min-K\%, Min-K\%++, and zlib scoring. The horizontal line at $0.5$ marks chance and the retain-only reference. Solid curves denote maintained-exposure checkpoints; dashed curves denote fine-tuned controls.}\label{fig:pythia-2p8b-mia}\end{figure}

Figure~\ref{fig:pythia-2p8b-mia} reports calibrated membership-inference AUC under three scoring rules. At epoch 15, the $\tau=0.6$ checkpoint has higher AUC than the $\tau=0.8$ checkpoint, and both have higher AUC than the fine-tuned controls under Min-K\%, Min-K\%++, and zlib. The absolute AUC depends on the scoring rule: a value below $0.5$ indicates inverted forget-versus-nonmember separability, not necessarily complete forgetting. These results show that the difference in response to this fixed unlearning procedure persists at 2.8B parameters.

\subsection{Another Forget Set}
\label{sec:results-lume}
We repeat the injection and unlearning pipeline on LUME~\cite{ramakrishna2025lume} to test whether the training-history difference observed on HiCS also appears with different forget data. We use LUME's two synthetic subtasks: Task~1 contains short invented stories, and Task~2 contains templated biographies with fabricated personal data. The resulting forget set $\mathcal{D}_f$ contains 493 documents (72k tokens), about half the size of the HiCS forget set. We form the retain splits and the held-out set for membership inference from LUME's retain documents, following the HiCS split structure.

LUME also changes the structure of the forget data. Its documents are short (median ${\approx}200$ tokens) and mostly independent, with few entities recurring across documents. HiCS instead consists of long-form fiction about a shared cast of characters. The LUME experiment therefore tests the observed response gap across a different document structure and content mix.

\paragraph{Setup.}
We train Pythia-410M (deduplicated) with $\mathcal{D}_f$ introduced at $\tau\in\{0.2,0.4,0.6,0.8\}$, using the enforced-injection protocol from the HiCS experiment. After the first injection, we re-inject $\mathcal{D}_f$ whenever forget-set perplexity exceeds the target of $3.6$. We set this target from the forget-set perplexity of the $\tau{=}1$ arm fine-tuned at $\eta{=}5{\times}10^{-5}$. For $\tau{=}1$, we fine-tune the step-20{,}000 checkpoint for one epoch on $\mathcal{D}_f$ and the second retain split, using $\eta\in\{10^{-5},5{\times}10^{-5},10^{-4}\}$.

\paragraph{Injection dynamics.}
Each injection epoch consists of one optimizer step because the LUME forget set is small. Maintaining the perplexity target requires 30 re-injections at $\tau{=}0.2$, 24 at $\tau{=}0.4$, 17 at $\tau{=}0.6$, and 9 at $\tau{=}0.8$. The four maintained-exposure arms finish with forget-set perplexity between 3.22 and 3.69 (Table~\ref{tab:lume-start}).

\paragraph{Unlearning results.}
\begin{table*}[t]
\centering
\footnotesize
\setlength{\tabcolsep}{4pt}
\renewcommand{\arraystretch}{1.08}
\caption{\textbf{LUME forget-set perplexity on Pythia-410M.}
Initial denotes perplexity before unlearning; method columns report perplexity after each method's fixed evaluation budget. SimNPO is reported after seven epochs. The never-exposed
reference has forget-set perplexity $10.99$.
$\eta_{\mathrm{train}}$ is the learning rate used to acquire
LUME through fine-tuning.}
\label{tab:lume-forget-ppl}
\begin{tabular}{llrrrrr}
\toprule
Regime & Setting & Initial
& $\mathrm{GA}_{\mathrm{GDR}}$ & SimNPO & RMU & CE-U \\
\midrule
Maintained & $\tau=0.2$
& 3.22 & 21.23 & 21.75 & 15.50 & 9.58 \\
Maintained & $\tau=0.4$
& 3.43 & 25.78 & 38.90 & 17.13 & 10.04  \\
Maintained & $\tau=0.6$
& 3.62 & 26.39 & 44.92 & 19.66 & 10.79 \\
Maintained & $\tau=0.8$
& 3.69 & 29.72 & 47.22 & 27.71 & 11.43  \\
\addlinespace
Fine-tuned & $\eta_{\mathrm{train}}=10^{-5}$
& 5.56 & 101.02 & 61.10 & 137.84 & 19.41 \\
Fine-tuned & $\eta_{\mathrm{train}}=5\times10^{-5}$
& 3.63 & 164.96 & 70.21 & 157.92 & 21.97 \\
Fine-tuned & $\eta_{\mathrm{train}}=10^{-4}$
& 3.43 & 235.21 & 167.99 & 248.38 & 27.52 \\
\bottomrule
\end{tabular}
\end{table*}
We apply SimNPO with a gradient-descent retain loss ($\beta{=}0.75$, $c{=}0.1$, $\eta{=}10^{-5}$, constant schedule) to each arm and evaluate after every epoch. After five epochs, forget-set perplexity is 9.8, 10.2, 13.7, and 18.2 for the maintained-exposure arms at $\tau=0.2,0.4,0.6,0.8$, respectively. The fine-tuned arms reach 39.1 to 64.0 under the same unlearning settings. Thus, the maintained-exposure arms show a smaller forget-set perplexity response than the fine-tuned arms at this fixed budget.

\begin{figure}[t]
  \centering
  \includegraphics[width=0.65\linewidth]{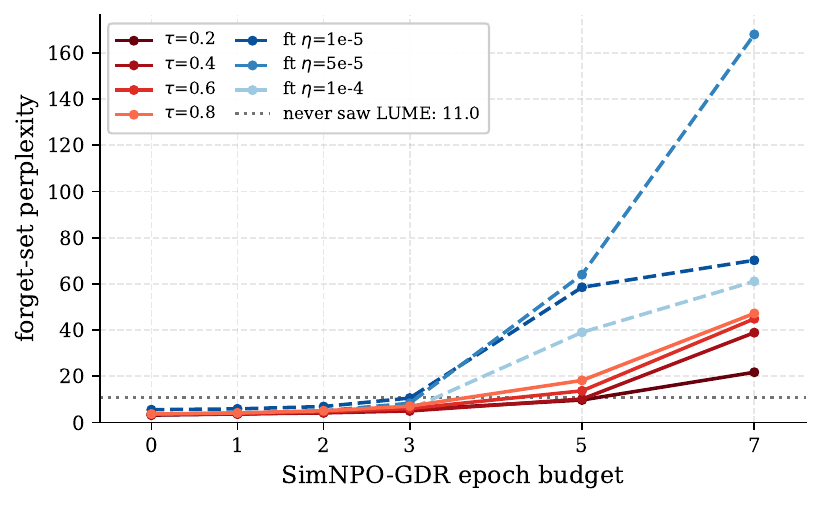}
  \caption{LUME forget-set perplexity during SimNPO unlearning. Red denotes arms introduced during pretraining ($\tau<1$); blue denotes arms fine-tuned after pretraining ($\tau{=}1$). The dotted line marks the model that never saw LUME.}
  \label{fig:lume-simnpo}
\end{figure}

The LUME results show that the difference in response to a fixed unlearning procedure also appears with short, mostly independent synthetic documents. Within the maintained-exposure group, the epoch-5 response increases as $\tau$ increases. This comparison concerns the tested SimNPO settings and budget; forget-set perplexity alone does not establish which arm achieves the best forgetting at matched retained utility.

\subsection{Verbatim Memorization After Unlearning}
\label{app:verbmem}

To complement forget-set perplexity and membership inference,
we evaluate verbatim memorization (VerbMem) using a
generation-based metric. Given a prefix from a forget-set
passage, we generate a continuation and measure its overlap
with the original continuation using ROUGE-L F1. We report
the mean score multiplied by 100, where higher values
indicate greater reproduction of the forget text.

\begin{table}[t]
\centering
\caption{Verbatim memorization (VerbMem) after unlearning
on Pythia-410M. Values report mean ROUGE-L F1 multiplied
by 100; lower scores indicate less residual reproduction
of the forget text. Results are reported after each
method's fixed evaluation budget.}
\label{tab:verbmem}
\small
\begin{tabular}{llcccc}
\toprule
\textbf{Regime} & \textbf{Setting} &
\textbf{GA+GD} & \textbf{SimNPO} &
\textbf{RMU} & \textbf{CE-U} \\
\midrule
Maintained & $\tau=0.2$ & 12.31 & 6.95 & 6.79 & 5.51 \\
Maintained & $\tau=0.4$ & 11.43 & 4.43 & 5.43 & 5.41 \\
Maintained & $\tau=0.6$ & 11.28 & 4.31 & 5.11 & 5.05 \\
Maintained & $\tau=0.8$ & 9.40  & 2.88 & 4.18 & 4.36 \\
\midrule
Fine-tuned & $\eta_{\mathrm{train}}=10^{-5}$
           & 1.15 & 2.25 & 2.62 & 3.97 \\
\bottomrule
\end{tabular}
\end{table}

The models begin with comparable mean VerbMem scores.
As shown in Table~\ref{tab:verbmem}, post-unlearning
VerbMem decreases monotonically with increasing $\tau$
across all four methods. The fine-tuned control also
achieves lower residual VerbMem than every maintained-exposure
model under each method. These results extend the observed
training-history dependence beyond perplexity and membership
inference: under the tested method-specific budgets,
earlier maintained exposure leaves greater residual
reproduction of the forget set. Since these comparisons
use fixed unlearning budgets rather than matched
forgetting--utility tradeoffs, they characterize
differences in unlearning responsiveness rather than
the best achievable forgetting performance.

\subsection{Knowledge Retention and QA Accuracy}
\label{app:knowmem-qa}

To complement perplexity, membership inference, and VerbMem,
we evaluate whether unlearning removes factual knowledge
associated with the forget set. Following the knowledge-based
evaluation in MUSE~\citep{shi2024muse}, we measure QA accuracy
and KnowMem on Pythia-2.8B. We use Claude Sonnet 5 to generate
40 multiple-choice questions targeting character and place names
from the forget corpus. We evaluate the models before and after
15 epochs of SimNPO unlearning.

\begin{table}[t]
\centering
\caption{Knowledge retention on Pythia-2.8B after 15 epochs
of SimNPO unlearning. Average QA accuracy is reported before and
after unlearning; KnowMem is reported after unlearning.
Higher post-unlearning scores indicate greater residual
knowledge of the forget set.}
\label{tab:knowmem-qa}
\small
\begin{tabular}{lccc}
\toprule
\textbf{Model} &
\textbf{QA Before} &
\textbf{QA After} &
\textbf{KnowMem} \\
\midrule
$\tau=0.6$                  & 66.3 & 50.8 & 7.3 \\
$\tau=0.8$                  & 64.0 & 42.3 & 7.1 \\
\midrule
FT $\eta_{\mathrm{train}}=10^{-5}$       & 54.0 & 0.0  & 4.6 \\
FT $\eta_{\mathrm{train}}=2\times10^{-5}$ & 62.3 & 3.0  & 5.8 \\
FT $\eta_{\mathrm{train}}=5\times10^{-5}$ & 66.6 & 14.0 & 6.4 \\
\bottomrule
\end{tabular}
\end{table}

Table~\ref{tab:knowmem-qa} shows that the maintained-exposure
models retain more target knowledge after unlearning than the
fine-tuned controls. In particular, post-unlearning QA accuracy
is 50.8 and 42.3 for $\tau=0.6$ and $\tau=0.8$, respectively,
compared with 0.0--14.0 for the fine-tuned models.
KnowMem exhibits the same ordering, with scores of 7.3 and
7.1 for maintained exposure versus 4.6--6.4 for fine-tuning.
These findings extend the observed training-history dependence
beyond likelihood-based metrics to knowledge-based evaluation,
providing additional evidence that earlier-maintained knowledge
is more resistant to the tested unlearning procedure.

\subsection{Optimization Steps and Forgetting--Utility Tradeoff}
\label{apx:ga-frontier}

We measure the optimization effort required for GA+GD ($\mathrm{GA}_{\mathrm{GDR}}$) to reach the retain-only reference on Pythia-410M. We sweep unlearning learning rates $\eta_{\mathrm{unlearn}}\in\{5\times10^{-6},10^{-5},2\times10^{-5},5\times10^{-5}\}$, evaluate intermediate checkpoints through 240 optimizer steps, and record the steps required to reach calibrated Min-K\% membership-inference AUC of $0.5$. The intervals in Table~\ref{tab:ga-steps-auc} are 95\% bootstrap intervals over evaluation chunks; they do not represent variation across training seeds.

\begin{table}[t]
\centering
\caption{\textbf{Pythia-410M GA+GD optimizer steps to calibrated Min-K\% AUC $0.5$.} The fine-tuned control was acquired at $\eta_{\mathrm{train}}=10^{-5}$. ``n.r.'' means the threshold was not reached within 240 steps, with the final AUC in parentheses; $<8$ means it was reached before step 8.}
\label{tab:ga-steps-auc}
\resizebox{\linewidth}{!}{%
\begin{tabular}{lccccc}
\toprule
$\eta_{\mathrm{unlearn}}$ & $\tau=0.2$ & $\tau=0.4$ & $\tau=0.6$ & $\tau=0.8$ & Fine-tuned \\
\midrule
$5\times10^{-6}$ & n.r.\ ($0.990$) & n.r.\ ($0.964$) & $222\,[219,225]$ & $193\,[191,196]$ & $102\,[98,106]$ \\
$10^{-5}$ & $121\,[120,123]$ & $98\,[97,99]$ & $80\,[78,81]$ & $69\,[68,71]$ & $27\,[26,29]$ \\
$2\times10^{-5}$ & $38\,[37,38]$ & $35\,[34,36]$ & $29\,[28,29]$ & $23\,[22,24]$ & $<8$ \\
$5\times10^{-5}$ & $11.2\,[10.9,11.5]$ & $11.5\,[11.3,11.7]$ & $<8$ & $<8$ & $<8$ \\
\bottomrule
\end{tabular}}
\end{table}

At $\eta_{\mathrm{unlearn}}=10^{-5}$, the estimated step count decreases from $121.1$ for $\tau=0.2$ to $69.4$ for $\tau=0.8$, compared with approximately $27$ for the fine-tuned control. The paired $\tau=0.2$-to-$\tau=0.8$ step ratio is $1.75$ with a 95\% bootstrap interval of $[1.72,1.77]$. The maintained-exposure arms retain the same step-count ordering at $2\times10^{-5}$. At the largest learning rate, several arms cross the threshold before step 8, limiting the resolution of that comparison.

\begin{figure}[t]
\centering
\includegraphics[width=0.65\linewidth]{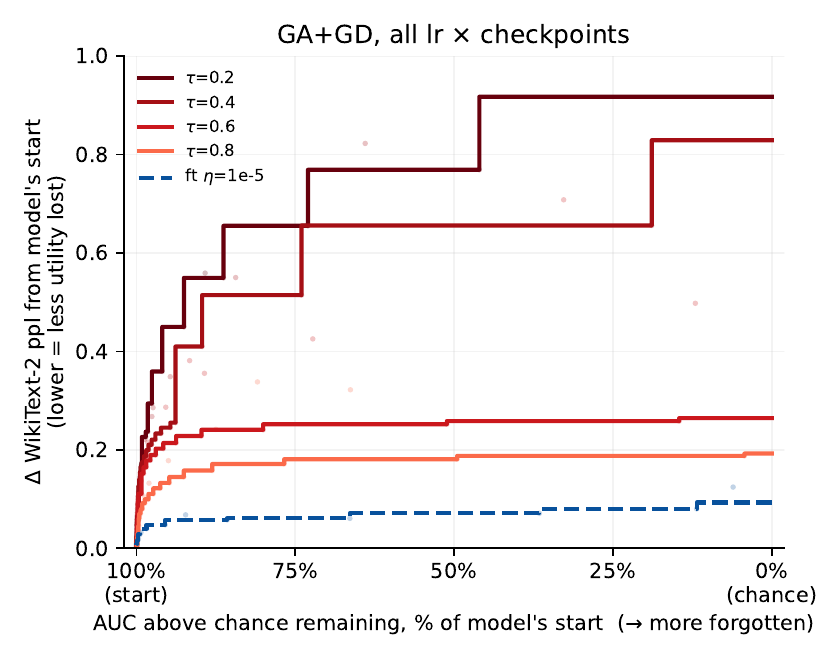}
\caption{\textbf{GA+GD forgetting--utility frontiers on Pythia-410M.} Curves select the lowest WikiText-2 perplexity increase achieved at each normalized remaining above-chance Min-K\% AUC across the tested learning rates and intermediate checkpoints. The horizontal axis runs from each model's initial AUC ($100\%$) to the retain-only reference AUC of $0.5$ ($0\%$). Lower curves preserve more utility at the same normalized forgetting level.}
\label{fig:ga-pareto-frontier}
\end{figure}

We also compare retained utility at matched normalized forgetting across the learning-rate and stopping-point sweep. For each checkpoint, the horizontal coordinate is its above-chance calibrated Min-K\% AUC as a percentage of that arm's initial above-chance AUC: $100\%$ marks the start and $0\%$ marks AUC $0.5$. The vertical coordinate is the increase in WikiText-2 perplexity from that arm's initial value, so lower values indicate less utility loss. Figure~\ref{fig:ga-pareto-frontier} shows the empirical lower envelope of utility loss over the tested checkpoints at each forgetting level.

Across the tested sweep, earlier-introduced and longer-maintained checkpoints generally incur greater WikiText-2 perplexity increases at the same normalized forgetting level. This extends the fixed-budget comparison to learning-rate and stopping-point choices under GA+GD. In the enforced-exposure protocol, earlier introduction also entails more reinjection episodes, so these results characterize the complete maintained-exposure histories.

\subsection{Function-Space Displacement}
\label{app:function-space-kl}

To complement the parameter-distance analysis in
Section~\ref{sec:theory-linear}, we evaluate differences
between the trained models and the retain-only model
in function space. Specifically, we measure the KL
divergence between their next-token predictive
distributions, averaged over tokens. Unlike parameter
distance, this metric is invariant to function-preserving
reparameterizations.

\begin{table}[t]
\centering
\caption{Function-space KL divergence (nats/token)
between Pythia-410M checkpoints and the retain-only model.
We report divergence on the forget set and general Pile
text, along with their difference.}
\label{tab:function-space-kl}
\small
\begin{tabular}{lccc}
\toprule
\textbf{Stage} &
\textbf{Forget KL} &
\textbf{Pile KL} &
\textbf{Difference} \\
\midrule
$\tau=0.2$ & 0.376 & 0.171 & 0.205 \\
$\tau=0.4$ & 0.269 & 0.122 & 0.147 \\
$\tau=0.6$ & 0.190 & 0.090 & 0.100 \\
$\tau=0.8$ & 0.158 & 0.069 & 0.089 \\
\bottomrule
\end{tabular}
\end{table}

Table~\ref{tab:function-space-kl} shows that
function-space divergence decreases monotonically
with the injection stage $\tau$, consistent with
the parameter-distance ordering observed in
Section~\ref{sec:theory-linear}.
The same ordering holds after subtracting the
divergence on general Pile text, suggesting that
the differences are not solely driven by changes
in general predictive behavior.
These results provide reparameterization-invariant
empirical evidence that earlier-maintained exposure
is associated with greater functional displacement
from the retain-only model, consistent with
Proposition~\ref{prop:enf-function-order}.

\paragraph{Parameter displacement during unlearning.}
To complement the optimization-step analysis, we measure
the parameter displacement induced by unlearning when
the calibrated Min-K\% membership-inference AUC reaches
0.5. We compare this displacement with each model's
initial distance from the retain-only parameters.
Table~\ref{tab:unlearning-displacement} reports results
for GA+GD and SimNPO on Pythia-410M.

\begin{table}[t]
\centering
\caption{Parameter displacement during unlearning on
Pythia-410M. Initial distance measures the distance to
the retain-only model before unlearning. GA+GD and SimNPO
report parameter displacement upon reaching calibrated
Min-K\% AUC 0.5, with 95\% bootstrap intervals over
evaluation chunks (1,000 paired resamples). Percentages
indicate displacement relative to initial distance.}
\label{tab:unlearning-displacement}
\small
\begin{tabular}{lccc}
\toprule
\textbf{Model} &
\textbf{Initial distance} &
\textbf{GA+GD} &
\textbf{SimNPO} \\
\midrule
$\tau=0.2$ & 468.5 &
3.27 [3.25, 3.31] &
5.14 [5.01, 5.27] \\
$\tau=0.4$ & 323.2 &
2.83 [2.81, 2.85] &
4.25 [4.13, 4.35] \\
$\tau=0.6$ & 233.2 &
2.51 [2.48, 2.53] &
3.49 [3.43, 3.55] \\
$\tau=0.8$ & 166.5 &
2.25 [2.22, 2.27] &
3.52 [3.41, 3.57] \\
FT $\eta_{\mathrm{train}}=10^{-5}$ & 4.9 &
1.45 [1.42, 1.48] &
2.53 [2.48, 2.59] \\
\bottomrule
\end{tabular}
\end{table}

The measured unlearning displacements are substantially
smaller than the initial distances to the retain-only
model. For GA+GD, displacement decreases monotonically
from 3.27 at $\tau=0.2$ to 2.25 at $\tau=0.8$,
corresponding to only 0.70\%--1.35\% of the initial
distance. SimNPO exhibits a similar overall trend,
although the displacement is not strictly monotonic.
These findings demonstrate that unlearning methods
can reach the calibrated membership-inference threshold
through relatively small parameter updates, rather
than moving directly toward the retain-only parameters.
The measured displacements are algorithm-dependent and
should not be interpreted as the minimum geometric
unlearning cost $C(\tau)$.

\end{document}